\documentclass{article}
\usepackage{microtype,graphicx,booktabs,hyperref}
\usepackage[preprint]{icml2027}
\usepackage{amsmath,amssymb,amsthm}
\usepackage{pgfplots}
\pgfplotsset{compat=1.16}
\definecolor{inkblue}{RGB}{20,82,145}
\definecolor{burnt}{RGB}{179,76,19}
\definecolor{pine}{RGB}{0,120,102}
\definecolor{vio}{RGB}{107,74,151}
\newtheorem{theorem}{Theorem}
\newtheorem{proposition}{Proposition}
\newcommand{\R}{\mathbb R}
\newcommand{\E}{\mathbb E}
\newcommand{\softmax}{\operatorname{softmax}}
\newcommand{\norm}[1]{\lVert #1\rVert}
\newcommand{\topk}{Top-$k$}
\newcommand{\topfour}{Top-4 + tail}
\newcommand{\tailfour}{Top-4 with student tail}
\newcommand{\renormfour}{Renormalized Top-4}
\newcommand{\full}{\textsc{Full}}
\newcommand{\ours}{\textsc{Adaptive}}
\newcommand{\shared}{\textsc{Shared}}
\newcommand{\draws}{\textsc{Systematic}}
\newcommand{\signed}{\textsc{Signed}}
\newcommand{\papername}{ADAPTIVE: Geometry-Aware Compression for Offline Distillation}
\icmltitlerunning{ADAPTIVE: Geometry-Aware Compression for Offline Distillation}
\makeatletter
\let\readrows\@@input
\makeatother
\begin{document}
\twocolumn[
\icmltitle{\papername}
\begin{icmlauthorlist}
\icmlauthor{Sanjukta Krishnagopal}{ucsb}
\end{icmlauthorlist}
\icmlaffiliation{ucsb}{Department of Computer Science, University of California, Santa Barbara, USA}
\icmlcorrespondingauthor{Sanjukta Krishnagopal}{sanjukta@ucsb.edu}
\icmlkeywords{knowledge distillation, compression, language models, low-rank adaptation}
\vskip 0.3in
]
\printAffiliationsAndNotice{}
\begin{abstract}
In offline distillation, we run the teacher once and reuse its predictions across training runs. Storing those predictions can take hundreds of gigabytes. Which information must we retain to preserve what the student learns? We introduce \ours{}, a geometry-aware compression method for offline distillation. With a fixed output layer, we show how the student's token vectors determine the gradient error caused by compression and derive a sharp bound on the change in training-loss differences between checkpoints. \ours{} uses this geometry to choose which tokens to retain and how to divide storage across positions. At 12 bytes per position on Qwen2.5-1.5B, \ours{} reduces predictive divergence from full distillation by \textbf{77\%} relative to Renormalized Top-4, the strongest of three sparse baselines tested. On Qwen2.5-0.5B, it outperforms both \tailfour{} and systematic sampling at \textbf{half the storage}. We further show how to correct errors that point in a common direction across positions. On Pythia-1B, reserving just 2.3\% of the budget for a single shared vector reduces divergence \textbf{20.7-fold} relative to uncorrected \ours{}. These results show how the geometry of the student's learning signal can guide the compression of teacher predictions.
\end{abstract}

\section{Introduction}
Knowledge distillation enables smaller models to learn from the predictions of larger, more capable teachers \citep{hinton,tan}. However, as models and datasets grow, retaining the teacher's predictions becomes increasingly expensive. \textbf{How can we compress the supervision provided by a teacher while preserving what the student learns?}

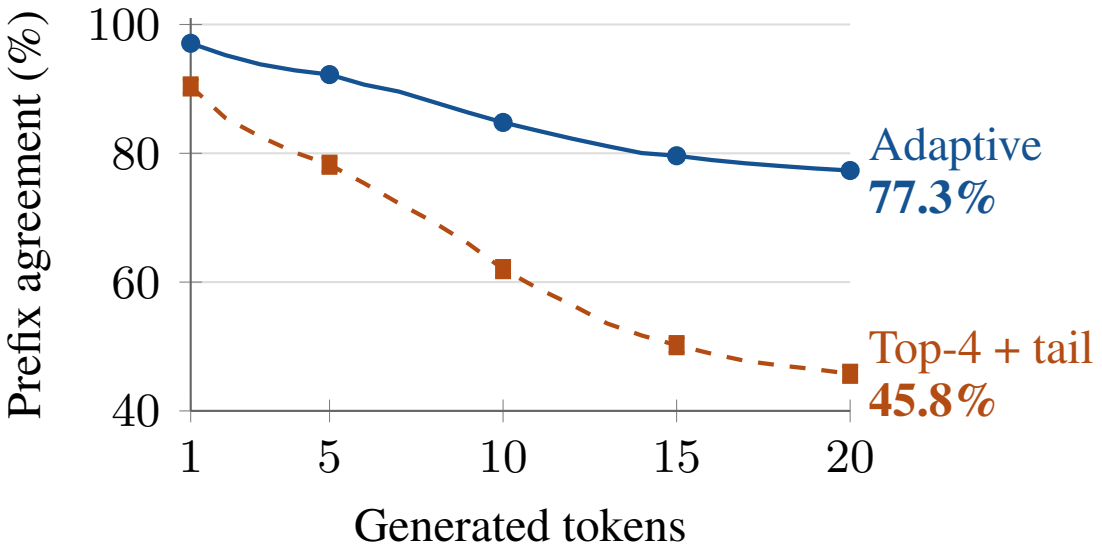
\begin{figure}[t]
\centering
{\small\textbf{How \ours{} spends the same 36 bytes}\par}
\smallskip
{\footnotesize
\begin{tabular*}{.98\linewidth}{@{\extracolsep{\fill}}lcrr@{}}
\toprule
Method & Entries by position & Headers & Total\\
\midrule
\textcolor{burnt}{\topfour{}} & $4\quad 4\quad 4$ & 0 bytes & 36 bytes\\
\textcolor{inkblue}{Adaptive} & $0\quad 4\quad 7$ & 3 bytes & 36 bytes\\
\bottomrule
\end{tabular*}\par}
\medskip
{\small\textbf{Agreement with full distillation on OPUS Books}\par}
\smallskip
{\footnotesize
\begin{tabular*}{.98\linewidth}{@{\extracolsep{\fill}}lrrr@{}}
\toprule
Training targets & chrF & Exact matches & Changed\\
\midrule
Full distributions & 29.74 & 2,880 & 0\\
\textcolor{burnt}{\topfour{}} & 29.56 & 1,318 & 1,562\\
\textcolor{inkblue}{Adaptive} & 29.87 & \textbf{2,227} & \textbf{653}\\
\bottomrule
\end{tabular*}\par}
\medskip
\begin{tikzpicture}
\begin{axis}[
  width=.72\linewidth,height=4.18cm,
  xmin=1,xmax=20,ymin=40,ymax=101,
  xtick={1,5,10,15,20},ytick={40,60,80,100},
  axis lines=left,axis line style={black!60,-},
  ylabel={Prefix agreement (\%)},xlabel={Generated tokens},
  label style={font=\small},tick label style={font=\footnotesize},
  ymajorgrids=true,grid style={black!13},
  clip=false]
\addplot[inkblue,thick,mark=*,mark size=1.4pt,mark indices={1,5,10,15,20}] coordinates
{(1,97.083) (2,95.243) (3,93.819) (4,92.882) (5,92.222) (6,90.660) (7,89.583) (8,87.951) (9,86.319) (10,84.792) (11,83.507) (12,82.257) (13,81.111) (14,80.035) (15,79.618) (16,78.958) (17,78.438) (18,78.021) (19,77.639) (20,77.326)};
\addplot[burnt,thick,dashed,mark=square*,mark size=1.5pt,mark indices={1,5,10,15,20}] coordinates
{(1,90.382) (2,85.486) (3,82.604) (4,80.139) (5,78.229) (6,75.347) (7,72.222) (8,69.306) (9,65.972) (10,62.014) (11,59.028) (12,56.424) (13,53.576) (14,51.701) (15,50.208) (16,48.889) (17,47.743) (18,47.049) (19,46.458) (20,45.764)};
\node[inkblue,font=\footnotesize,anchor=west,align=left] at (axis cs:20,77.326) {Adaptive\\\textbf{77.3\%}};
\node[burnt,font=\footnotesize,anchor=west,align=left] at (axis cs:20,45.764) {\topfour{}\\\textbf{45.8\%}};
\end{axis}
\end{tikzpicture}
\caption{\textbf{At equal storage, \ours{} reproduces 909 more translations than \tailfour{}.} The top example illustrates how \ours{} reallocates three-byte entries, using one header byte per position. Below, we compare Qwen2.5-1.5B students on 960 prompts across three seeds. We score chrF against human references and exact matches against the fully distilled student. Curves show token agreement through each step of greedy decoding (post hoc, 20-token limit).}
\label{fig:agreement}
\end{figure}

In \emph{offline distillation}, we compute teacher predictions once and reuse the saved file, or \emph{cache}, across training runs \citep{peng,busbridge}. For example, storing Qwen2.5's next-token probabilities in half precision (two bytes per probability) requires about 304\,GB per million training positions. A common solution is to retain only the most probable tokens \citep{tan,rys}. At 18 bits per token identifier and six per probability, four entries cost just 12 bytes per position, reducing storage by more than four orders of magnitude.

But are the most probable tokens the most informative for learning? If a student already agrees with its teacher on the most likely tokens, storing them may discard the alternatives from which it could learn most. In our translation experiments, keeping the top four and distributing the remaining probability according to the initial student (\topfour{}) changes the average score by just 0.18 chrF points \citep{chrf}. Yet the student produces different text from full distillation on \textbf{more than half the prompts} (Figure~\ref{fig:agreement}).

In this work, we show how the \textbf{geometry of the student's output space} helps identify which information to retain. With a fixed output layer, the teacher influences the gradient only through a probability-weighted average of the student's token vectors. Moving probability between nearby vectors therefore changes the gradient less than moving the same probability between distant vectors. We derive a sharp bound on how this gradient error affects training-loss differences between checkpoints.

Building on this result, we introduce \ours{}, a geometry-aware compression method for offline distillation. \ours{} uses gradient error to decide \emph{which tokens to retain} and \emph{how many to store at each position}. This lets us spend a fixed budget where additional information most improves the learning signal.

We compare students trained with compressed and complete teacher distributions \citep{stanton}. Their average predictive divergence on identical prefixes is the \emph{replay error}. We also show how systematic gradient errors can persist across a batch, motivating a single correction shared across positions.

\paragraph{Contributions.}
\begin{itemize}
\item \textbf{A geometric theory of supervision compression.} We characterize the hidden-state gradient error exactly and bound its effect on training-loss differences. To our knowledge, \ours{} is the first offline distillation method to use this error for both token selection and corpus-wide storage allocation (Sections~\ref{sec:objective}--\ref{sec:method}).
\item \textbf{Lower replay error than all three sparse baselines tested.} At 12 bytes per position on Qwen2.5-1.5B, \ours{} cuts replay error by \textbf{77\%} versus the strongest, \renormfour{}. Compared with \tailfour{}, exact agreement with full distillation rises from \textbf{45.8\% to 77.3\%} across 2,880 outputs capped at 20 tokens (post hoc, Section~\ref{sec:exp}).
\item \textbf{Improved fidelity at half the storage.} Across 36 runs per method on Qwen2.5-0.5B, six-byte \ours{} reduces pooled replay error by \textbf{56\%} versus \tailfour{} and \textbf{34\%} versus systematic sampling, both at twelve bytes per position (Section~\ref{sec:reuse}).
\item \textbf{A shared correction for systematic gradient errors.} We derive an exact criterion for when a correction improves the expected squared error of the batch mean under independent uniform sampling. On Pythia-1B, reserving \textbf{2.3\% of the budget} for this correction reduces replay error \textbf{20.7-fold} relative to uncorrected \ours{} (Section~\ref{sec:shared}).
\end{itemize}

\section{Related Work}
\paragraph{What does a sparse cache preserve?}
A teacher can provide complete sequences \citep{kim} or probabilities at each token \citep{hinton,tan}. In the latter setting, the tokens we keep affect storage \citep{peng}, computation \citep{rys} and reasoning accuracy \citep{ghita}. Prior work restricts normalization \citep{khan} or reweights the tail \citep{dasgupta}. \citet{ansh} preserve gradients in expectation by sampling teacher tokens. \citet{dwe} use geometry to pair tokens and reduce variance during sparse backpropagation. Even an unbiased sampler can introduce a persistent error when we reuse one file. With a frozen output layer, common in low-rank adaptation \citep{lora}, we can measure that error before training.

\paragraph{Selecting what to distill.}
A second choice is how much to store at each position. Earlier methods select examples or positions \citep{wang,he,tavor}. In on-policy distillation, the student generates its own prefixes \citep{mini,agarwal,jin}, so sparse gradient estimates \citep{meng,yang} and selection by correction direction \citep{xiong} can adapt as it learns. SparseOPD \citep{miao} allocates entries within each batch. In offline distillation, we know all the prefixes in advance. We can therefore trade storage between positions even if they never appear in the same batch.

\paragraph{Preserving learning under compression.}
Like work on coresets \citep{craig,gradmatch} and dataset distillation \citep{zhao,caz,kinoshita}, we seek to preserve how the training data shape learning. Following task-based quantization \citep{task}, we keep each example and compress its target according to the resulting loss error. The shared correction also relates to gradient quantization and error feedback \citep{qsgd,error}. In our setting we can compute the correction once, when writing the cache.

\section{What Must a Cache Preserve?}
\label{sec:objective}

For our translation student, saving every probability would take about 304,000 bytes per position. Can we reproduce the same training signal with a smaller summary? To answer this, we trace how the teacher enters the loss.

\paragraph{Setting.}
At each training prefix $x_i$, the teacher supplies a distribution $t_i\in\Delta^{V-1}$ over the shared vocabulary. For $i=1,\ldots,n$, the student predicts
\[
 p_i(\theta)=\softmax(Eh_i(\theta)),
\]
where $h_i(\theta)\in\R^d$ is the final hidden state. Each row $e_v^\top$ of the output matrix $E\in\R^{V\times d}$ maps this state to a score for token $v$. We freeze $E$ and allow the network below it to change.

The student learns from two sources, the teacher's probabilities and the observed next tokens $y_i$. To separate their contributions, let $H$ collect the hidden states and $T=(t_i)_{i=1}^n$ the teacher distributions. At temperature one the objective is
\begin{align}
 \mathcal L_T(H)&=\frac1n\sum_i \ell(t_i,h_i), \nonumber\\
 \ell(t,h)&=-t^\top\log\softmax(Eh), \nonumber\\
 \mathcal R_T(H)&=(1-\lambda)\mathcal L_Y(H)+\lambda\mathcal L_T(H),
 \label{eq:mix}
\end{align}
where $Y$ contains the one-hot labels and $\lambda\in[0,1]$ controls the weight of the teacher. Since compression leaves the label loss unchanged, it suffices to study the soft loss $\mathcal L_T$.

\subsection{Which errors affect the gradient?}
\label{sec:stat}
To see what the encoder must preserve, let $m_i=E^\top t_i$ denote the teacher-weighted mean of the student's output vectors. The cross-entropy loss and its gradient are
\begin{align}
 \ell(t_i,h_i) &= \log\sum_v \exp(e_v^\top h_i)-h_i^\top m_i,
 \label{eq:loss}\\
 \nabla_{h_i}\ell(t_i,h_i)&= E^\top p_i-m_i. \label{eq:grad}
\end{align}
Both expressions depend on the teacher \emph{only through $m_i$}, as expected for this exponential family \citep{wj}. Although training changes $p_i$, it leaves $m_i$ fixed. Hence saving $m_i$ at each position would reproduce the full loss and, in exact arithmetic with identical batch order and random draws, every training update.

For the 1.5B translation model, however, storing even this mean in half precision takes 3,072 bytes, 256 times our budget. Let $\widehat m_i$ be the mean recovered from the cache. We measure the error at position $i$ and its average squared magnitude by
\begin{equation}
 r_i=m_i-\widehat m_i,\qquad
 D=\frac1n\sum_i\norm{r_i}^2.
 \label{eq:distortion}
\end{equation}
By Eq.~\eqref{eq:grad}, replacing $m_i$ by $\widehat m_i$ adds exactly $r_i$ to the gradient of the soft loss at the same hidden state. For example, moving probability $\delta$ from token $a$ to token $b$ contributes $\delta^2\norm{e_a-e_b}^2$ in squared error. Thus the relevant geometry is the Euclidean geometry of the rows of $E$. Moving the same mass twice as far \textbf{quadruples the squared gradient error}.

\subsection{When does compression preserve the better checkpoint?}
\label{sec:uniform}
Suppose we train two students at different learning rates and score both checkpoints on the same training text. Using the cache, checkpoint A has a lower loss than B. Would A still win if we rescored both with the full teacher predictions?

If A leads by 0.03 and compression can change the loss gap by at most 0.01, A must still lead by at least 0.02. A lead of 0.005 would leave the winner uncertain.

Theorem~\ref{thm:loss} bounds this change using the mean squared gradient error $D$ from Section~\ref{sec:stat}. This gives us a quantity to minimize \emph{before training}, even when the bound is too loose to certify a particular ranking.

Let $H_A,H_B$ collect the checkpoints' final hidden states. We measure their distance by the root mean squared change across positions,
\[
 s(A,B)=\sqrt{\frac1n\sum_i\norm{h_{i,A}-h_{i,B}}^2}.
\]
Write $G=\mathcal R_T(H_B)-\mathcal R_T(H_A)$ for A's lead under the full training loss in Eq.~\eqref{eq:mix}, and $\widehat G$ for its lead using the cache.

\begin{theorem}[Effect of compression on training loss]\label{thm:loss}
\emph{Two checkpoints.} For any A and B with the same fixed output layer,
\[
 |G-\widehat G|\le\lambda\,s(A,B)\sqrt D .
\]
This bound is sharp over unrestricted hidden states.

\emph{Choosing among many checkpoints.} Suppose every pair in a class $\mathcal H$ has distance at most $R$. If $\widehat H\in\mathcal H$ has compressed loss within $\epsilon$ of the infimum over this class, then
\[
 \mathcal R_T(\widehat H)-\inf_{H\in\mathcal H}\mathcal R_T(H)
 \leq \epsilon+\lambda R\sqrt D .
\]
\end{theorem}

\paragraph{What determines the margin?}
The cache introduces a root mean squared gradient error of $\sqrt D$ in the soft loss. Its effect on the gap is small when the two checkpoints have similar hidden states, because compression then changes both losses by nearly the same amount. The factor $\lambda$ accounts for the teacher's weight in training. Thus a lead larger than $\lambda s(A,B)\sqrt D$ \textbf{guarantees the same winner} (proof in Appendix~\ref{app:sharp}).

\paragraph{What if the winner changes?}
If we select the lowest-loss checkpoint under the cache, then $\epsilon=0$. The second part guarantees that even if another checkpoint wins under full distillation, it can beat our choice by at most $\lambda R\sqrt D$ in full training loss. Thus reducing $D$ tightens the guarantee even before we know which checkpoints training will produce.

For two checkpoints we can measure $s$ directly. Only the second part needs a common bound $R$. In our Qwen models, frozen final normalization guarantees such a bound (Appendix~\ref{app:diameter}). 
\paragraph{How tight is the guarantee?}
When we rescored nine 1.5B checkpoints, \ours{} preserved all 36 pairwise training-loss rankings. The bound certified none of them because it allows for the worst possible alignment of errors and hidden-state changes (Appendix~\ref{app:diameter}).

\paragraph{From the guarantee to \ours{}.}
For any fixed pair of checkpoints, \emph{$D$ is the only term in the bound that depends on the cache}. Reducing $D$ therefore tightens the bound for every pair at once. We now turn this objective into a rule for spending a fixed number of bytes.

\section{ADAPTIVE: How to Spend the Storage Budget}
\label{sec:method}

Suppose we can save two probabilities at a particular position. Should we keep the teacher's two most likely tokens, or the two on which the student disagrees most? \ours{} tries both and keeps the better reconstruction. We first illustrate this choice at one position, then show how the encoder decides how many entries each position receives.

\begin{table}[t]
\centering
\caption{\textbf{Which two tokens should we save?} In this illustrative example, A and B are most likely, but the models disagree most on C and D. Bold entries are stored teacher probabilities after rounding. The other entries are reconstructed. Values are percentages rounded for display.}
\label{tab:example}
\small
\begin{tabular*}{\linewidth}{@{\extracolsep{\fill}}lrrrrr@{}}
\toprule
Token & A & B & C & D & E\\
\midrule
Teacher $t$ & 50 & 25 & 15 & 8 & 2\\
Initial student $s$ & 49 & 24 & 5 & 20 & 2\\
Gap $|t-s|$ & 1 & 1 & 10 & 12 & 0\\
\midrule
Store A, B & \textbf{51.0} & \textbf{25.8} & 7.7 & 7.7 & 7.7\\
\textcolor{inkblue}{Store C, D} & 50.5 & 24.7 & \textbf{14.5} & \textbf{8.2} & 2.1\\
\bottomrule
\end{tabular*}
\end{table}

\subsection{Which probabilities should we store?}
\label{sec:tail}
\paragraph{1. Choose two candidate sets.}
In Table~\ref{tab:example}, the teacher gives A and B most of its probability. The student already predicts both to within one percentage point. It underestimates C by ten points and overestimates D by twelve. Saving C and D would allow us to correct both errors directly.

More generally, let $t$ and $s$ denote the teacher and initial student distributions at this position. For a given count $k$, we try the $k$ largest values of $t_v$ and the $k$ largest values of $|t_v-s_v|$. The gap only determines which tokens to consider. \textbf{Both candidates store token IDs and the teacher's probabilities.}

\paragraph{2. Reconstruct the missing probabilities.}
Suppose we store C and D. After six-bit rounding, their probabilities are 14.5\% and 8.2\%, leaving about 77.3\% for A, B and E. We can divide this mass equally or follow the initial student's proportions of $49:24:2$.

\ours{} also allows mixtures of these two choices. Let $S$ denote the stored tokens, $V$ the vocabulary size and $\rho$ the remaining probability mass. Each omitted token $v$ receives
\[
 \widehat t_v=\rho\left(\alpha\frac{s_v}{\sum_{u\notin S}s_u}
                 +\frac{1-\alpha}{V-|S|}\right).
\]
Thus $\alpha=1$ follows the student and $\alpha=0$ gives a uniform distribution over omitted tokens. The remaining question is how to choose $\alpha$.

\paragraph{3. Keep the smaller gradient error.}
For each candidate, we try 16 values of $\alpha$. We keep the one that brings the reconstructed mean closest to the teacher's mean, minimizing
\[
 \left\|E^\top t-E^\top\widehat t\right\|^2.
\]
By Eq.~\eqref{eq:grad}, this is \emph{precisely the squared error in the gradient at the final hidden state}. With A and B stored, the best fit distributes the remaining mass uniformly (error $0.005317$). With C and D stored, it follows the student (error $0.000133$). Thus \ours{} keeps C and D for $k=2$. Appendix~\ref{app:worked} gives the output vectors and calculation.

\subsection{How many tokens should we store at each position?}
\label{sec:allocate}
Where would three more bytes do the most good? At each position $i$, we try storing $k=0,\ldots,15$ tokens and call the smaller of the two fitted errors $d_i(k)$. At $k=0$, the mixture alone describes the entire distribution. For $k<15$, the benefit of one more entry is
\[
 \Delta_i(k)=d_i(k)-d_i(k+1).
\]
The larger this difference, the more gradient error we remove for the same three bytes.

Each position needs one byte for $k$ and $\alpha$, and each stored token costs three bytes for its ID and probability. Thus the 36 bytes in Figure~\ref{fig:agreement} leave room for eleven entries across three positions. In general, with $B$ bytes for $n$ positions, we seek
\begin{equation}
 \min_{k_1,\ldots,k_n}\sum_i d_i(k_i)
 \quad\text{s.t.}\quad \sum_i k_i\leq C,\quad
 C=\left\lfloor\frac{B-n}{3}\right\rfloor.
 \label{eq:allocate}
\end{equation}
Why not always take the largest $\Delta_i(k)$? Because of rounding, one entry may barely reduce the error even when two together reduce it substantially. We therefore rank groups of entries by their \emph{average error reduction per byte} \citep{shoham}. We take the best groups first and use any leftover space for smaller improvements (Appendix~\ref{app:worked}).

The resulting files can be quite uneven. At 12 bytes per position on the 1.5B translation task, \ours{} stores at most one token at 45.2\% of positions and seven or more at 17.5\%.

\subsection{Reusing the cache during training}
The initial student supplies the missing probabilities during decoding. We therefore run it once on the original prefixes before training. At position $i$ the resulting mean $\widehat m_i=E^\top\widehat t_i$ enters the mixed-loss gradient as
\[
 E^\top p_i(\theta) - \big[(1-\lambda)e_{y_i}+\lambda\widehat m_i\big].
\]
\emph{Only the first term changes during training.} Thus the student learns from the same reconstructed targets even as its own predictions change, and we can reuse the file across runs.

\section{How Closely Does the Student Match Full Distillation?}
\label{sec:exp}

Does preserving the gradient at training positions help the student reproduce full distillation on new text? We first compare next-token predictions on identical prefixes. We then let each student generate its own translation, so that an early difference can change the rest of the sentence.
\subsection{Experimental setup}
\label{sec:setup}
\paragraph{Models and data.}
We distill instruction-tuned Qwen2.5 models into base students \citep{qwen} on OPUS Books \citep{opus}. We translate German and French into English, and English into Spanish. Our main experiment uses a 3B teacher and a single multilingual 1.5B student. To test reuse across training runs, we also distill a 1.5B teacher into separate 0.5B students for each direction on disjoint data.

In both studies we train LoRA adapters in the final two blocks using Adam \citep{adam}. For each of three seeds, we keep the initialization and batch order fixed and vary only the targets (Appendices~\ref{app:qwen} and~\ref{app:pairing}).

\paragraph{Baselines.}
Our reference (\full{}) gives equal weight to the observed tokens and the full teacher distributions. \renormfour{} \citep{rys} rescales the four stored probabilities to sum to one. \tailfour{} (\topfour{}) uses the same entries but assigns the remaining mass to omitted tokens in proportion to the initial student's predictions. We also train on labels alone (Labels) or mix them with initial student predictions (Self) \citep{born,menon}.

Random Sampling KD (RSKD) draws tokens independently from the teacher with replacement \citep{ansh}. Each draw costs only a token ID, so the same 12 bytes buy five or six samples. On the 0.5B student we also spread the draws across the probability distribution using systematic sampling and test \signed{}, which stores the four largest teacher--student probability gaps with their signs.

\paragraph{Metrics.}
On each held-out reference prefix $x$, we compare the predictions of the cache-trained student $p_C$ with those of the fully distilled student $p_F$. We call the average symmetric KL divergence between them \emph{replay error},
\begin{equation}
 J=\tfrac12\E_x\big[(p_C-p_F)^\top
       (\log p_C-\log p_F)\big].
 \label{eq:replay}
\end{equation}
If the two students assign identical probabilities on every prefix, $J=0$. Since even a small change can alter the most likely token, we also report how often the students disagree on that token. Both measures include the end token. To assess translation quality separately, we decode greedily from the source prompt and average chrF, a measure of character overlap with human translations, \citep{chrf} over directions and seeds.

\begin{table*}[t]
\centering\small
\caption{\textbf{\ours{} outperforms all tested 12-byte baselines on replay error and next-token agreement with \full{}.} Replay error $J$ and next-token disagreement (Dis., \%) compare students to \full{} at the same step. Perplexity (PPL) and accuracy (Acc., \%) use reference content tokens. The 1.5B scores use validation-selected checkpoints except for RSKD and \renormfour{}, evaluated at the common 288-step endpoint. Results average three directions and three seeds. Dashes mark comparisons outside this experiment.}
\label{tab:main}
\begin{tabular*}{\textwidth}{@{\extracolsep{\fill}}lrrrrrrrrr@{}}
\toprule
 & \multicolumn{4}{c}{Qwen2.5-1.5B-Instruct $\rightarrow$ 0.5B} &
 \multicolumn{5}{c}{Qwen2.5-3B-Instruct $\rightarrow$ 1.5B}\\
\cmidrule(lr){2-5}\cmidrule(l){6-10}
Method & $10^3J\downarrow$ & Dis.$\downarrow$ & PPL$\downarrow$ & Acc.$\uparrow$ & $10^3J\downarrow$ & Dis.$\downarrow$ & PPL$\downarrow$ & Acc.$\uparrow$ & chrF$\uparrow$\\
\midrule
Labels & 140.387 & 23.69 & 15.99 & 47.03 & 282.516 & 28.32 & 9.73 & 53.82 & 25.70\\
Self & 535.981 & 29.60 & 15.39 & 46.74 & 643.749 & 26.33 & 10.29 & 53.84 & 24.04\\
\full{} & 0 & 0 & 15.54 & 47.49 & 0 & 0 & 9.51 & 54.02 & 29.74\\
\midrule
\signed{} & 475.830 & 29.01 & 19.00 & 46.01 & -- & -- & -- & -- & --\\
\renormfour{} & -- & -- & -- & -- & 4.678 & 3.95 & 9.53 & 53.97 & --\\
RSKD & -- & -- & -- & -- & 30.280 & 9.84 & 9.52 & 54.00 & --\\
\draws{} & 4.105 & 5.62 & 15.50 & 47.58 & -- & -- & -- & -- & --\\
\topfour{} & 6.611 & 4.86 & 15.62 & 47.41 & 9.173 & 5.40 & 9.55 & 54.04 & 29.56\\
\ours{} & \textbf{0.568} & \textbf{1.36} & 15.57 & 47.49 & \textbf{1.063} & \textbf{1.64} & 9.51 & 54.05 & 29.87\\
\bottomrule
\end{tabular*}
\end{table*}

\subsection{Lower replay error at the same storage budget}
\label{sec:main}
\ours{} achieves the \textbf{lowest replay error and fewest next-token disagreements} for both student sizes among the 12-byte baselines in Table~\ref{tab:main}.

On the 1.5B student, \renormfour{} nearly halves the replay error of \tailfour{}. Even this stronger baseline incurs \textbf{4.4 times the replay error} of \ours{}. The difference persists across all three seeds (Appendix~\ref{app:sparse}).

The gap is largest for Random Sampling KD. Across 30,861 predictions, it disagrees with \full{} on 3,038 tokens, compared with 505 for \ours{}. Its replay error is \textbf{28.5 times as large}, although the two students differ in accuracy by only 0.05 percentage points. We reuse one sampled file across seeds.

\paragraph{909 more translations match \full{}.}
\label{sec:generation}
For generation we compared \ours{} with \tailfour{}, the baseline from Figure~\ref{fig:agreement}. After five tokens, 92.2\% of \ours{} continuations still match \full{}, compared with 78.2\% for \topfour{}. With a 20-token limit, exact string agreement rises from 45.8\% to 77.3\%. Thus \ours{} preserves \textbf{909 additional outputs} across 960 prompts and three seeds. The gain is 31.56 percentage points (paired 95\% interval $[29.62,33.54]$). This post hoc analysis resamples prompts and conditions on the fitted models (Appendix~\ref{app:generation}).

Two translations can differ in wording and still be equally good. When scored against human translations, \ours{} and \topfour{} differ by only 0.31 chrF points on average (29.87 versus 29.56, Table~\ref{tab:quality}).

\subsection{Closer predictions at half the storage}
\label{sec:reuse}
Can we keep the advantage if we halve the file size? On the 0.5B student, six-byte \ours{} reduces pooled replay error by \textbf{56\% compared with twelve-byte \topfour{} and 34\% compared with twelve-byte systematic sampling}. 

We wrote one file per method, budget and translation direction. We reused each file to train the student with two learning rates, two adapter ranks and three random seeds. Across three directions, this gives 36 runs per method and budget. At half the storage, \ours{} beat systematic sampling in 24 of 36 runs. At equal storage, it \textbf{beat both alternatives in all 36} (Appendix~\ref{app:selection}).

Would this change which model we choose? All three methods picked the same learning rate and rank as \full{} in all nine searches. Here the gain is that we can make \emph{the same choice with a file half the size}.

\subsection{When does the allocation matter most?}
\label{sec:selection}
How much of the gain comes from choosing the tokens, and how much from varying their number? To separate these decisions, we first give the available entries to the largest teacher probabilities across the training set (Mass). We then keep the number of entries at each position fixed but let \ours{} choose the tokens and reconstruct the omitted probabilities (Mass + fit). In a single-seed comparison across three directions, this change alone \textbf{reduces replay error by 70\%} (Appendix~\ref{app:extra}).

\begin{table}[t]
\centering\small
\caption{\textbf{The same fidelity threshold at one third of the storage.} The first tested budget with $10^3J\le3$ is 6 bytes for \ours{} and 18 for \topk{}. Columns give bytes per training position. Lower values of $10^3J$ indicate closer predictions. We pool three directions and two seeds for the 0.5B student.}
\label{tab:budget}
\begin{tabular*}{\columnwidth}{@{\extracolsep{\fill}}lrrrr@{}}
\toprule
Method & 6 & 9 & 12 & 18\\
\midrule
\readrows rate_rows.tex 
\bottomrule
\end{tabular*}
\end{table}

Varying the number of entries helps most at small budgets. Using two new seeds, we compared \ours{} with Mass + fit at four budgets (Table~\ref{tab:budget}). Both use the same reconstruction for any given entry count. Only \ours{} assigns more entries where they most reduce gradient error. This reduces replay error by \textbf{42.6\% at six bytes}, improving all six runs, but by just 5.2\% at eighteen bytes.

How much storage does this save? Among the budgets tested, \ours{} first reached our prespecified target of $10^3J\leq 3$ at six bytes per position. Mass + fit needed nine and \topk{}, which stores the same number of tokens everywhere, needed eighteen. Neither sampling method reached the target.

\subsection{Which positions benefit from extra storage?}
\label{sec:decision}
To see where those extra entries go, consider a budget of one token per position on average. We could store one everywhere, or skip positions where the student already agrees with the teacher and use the savings elsewhere. We tested these choices at four bytes per position on an instruction-tuned 0.5B student that usually finishes translating within 20 tokens (Appendix~\ref{app:decision}).

\ours{} makes this trade by measuring gradient error. Compared with allocating by teacher probability (Mass + fit), it moves 2,527 of 6,009 entries. Where it stores fewer entries, the initial student and teacher predict the same next token \textbf{97.1\%} of the time. Where it stores more, they agree only \textbf{34.2\%} of the time.

Could we simply give more space to the largest probability gaps? This rule improves on storing one token everywhere, reducing the number of translations that differ from \full{} from 240 to 163 out of 1,152. Using the student's output geometry to allocate the same 24,036 bytes cuts the count to \textbf{132 changed translations}, 45\% fewer than uniform allocation. All three methods use the same reconstruction for a given count, so the gain comes from \emph{where we spend the bytes}.

\section{Exploiting Shared Structure in Compression Errors}
\label{sec:shared}

Moving entries between positions reduces individual gradient errors. What if the errors that remain all point in the same direction? If compression introduces a similar error at many positions, we can \emph{store that error once and correct it everywhere}.

We call this extension \shared{}. On Pythia-1B, reserving just \textbf{2.3\% of the budget} for this vector reduces replay error by a factor of 20.7. To understand when the trade is worthwhile, we first examine what happens to the errors as we average them.

\begin{table}[t]
\centering\small
\caption{\textbf{Correcting the mean reduces replay error by a factor of 20.7 on Pythia.} We average eight windows with rank-two adapters. All values are in units of $10^{-6}$. $D$ measures individual errors, $B_r$ the squared bias and $S_{64}$ the expected squared error after averaging 64 positions. Only $J$ requires training. Fixed-3 fits three entries per position.}
\label{tab:shared}
\begin{tabular*}{\columnwidth}{@{\extracolsep{\fill}}lrrrr@{}}
\toprule
Method & $D$ & $B_r$ & $S_{64}$ & $J$\\
\midrule
\signed{} & 2,197 & 2.88 & 37.16 & 3.05\\
\topfour{} & 3,006 & 5.66 & 52.54 & 7.73\\
Fixed-3 & 2,049 & 39.73 & 71.13 & 65.03\\
\ours{} & \textbf{960} & 16.16 & 30.90 & 25.20\\
\shared{} & 980 & \textbf{0.32} & \textbf{15.62} & \textbf{1.22}\\
\bottomrule
\end{tabular*}
\end{table}

\subsection{How do compression errors combine in a batch?}
\begin{figure*}[t]
\centering
\begin{tikzpicture}
\begin{semilogxaxis}[width=.49\textwidth,height=4.95cm,
xmin=1,xmax=64,ymin=-22,ymax=19,log basis x=2,
xtick={1,2,4,8,16,32,64},xticklabels={1,2,4,8,16,32,64},
ytick={-20,-10,0,10},tick label style={font=\footnotesize},
axis lines=left,axis line style={black!60,-},label style={font=\small},
xlabel={Positions averaged ($m$)},ylabel={Reduction in $S_m$ ($10^{-6}$)},
ymajorgrids=true,grid style={black!12}]
\addplot[black!55,dashed] coordinates {(1,0) (64,0)};
\addplot[black!55,dotted] coordinates {(2.262,-22) (2.262,19)};
\addplot[inkblue,very thick,domain=1:64,samples=160] {15.842852-35.829107/x};
\addplot[mark=*,only marks,inkblue,mark size=1.9pt] coordinates {(2.262,0)};
\node[anchor=west,font=\footnotesize] at (axis cs:2.55,-5) {$m=2.26$};
\node[anchor=west,font=\footnotesize,inkblue] at (axis cs:6,6) {Correction helps};
\end{semilogxaxis}
\end{tikzpicture}
\hfill
\begin{tikzpicture}
\begin{axis}[width=.49\textwidth,height=4.95cm,
xmin=.5,xmax=8.5,ymin=0,ymax=76,
xtick={1,2,3,4,5,6,7,8},xticklabels={W1,W2,W3,W4,P,H,M,F},
ytick={0,20,40,60},tick label style={font=\footnotesize},
axis lines=left,axis line style={black!60,-},label style={font=\small},
xlabel={Evaluation window},ylabel={$J_{\rm Adaptive}/J_{\rm Shared}$},
legend style={draw=none,font=\footnotesize,at={(.02,.98)},anchor=north west,fill=white},
ymajorgrids=true,grid style={black!12}]
\addplot[inkblue,only marks,mark=*,mark size=2pt] coordinates
{(1,21.59) (2,13.395) (3,35.691) (4,13.895) (5,47.508) (6,46.312) (7,52.001) (8,20.629)};
\addlegendentry{Rank 2}
\addplot[burnt,only marks,mark=square*,mark size=2pt] coordinates
{(1,17.347) (2,19.135) (3,31.581) (4,23.425) (5,69.628) (6,23.691) (7,25.527) (8,58.801)};
\addlegendentry{Rank 4}
\end{axis}
\end{tikzpicture}
\caption{\textbf{Predicting and measuring the benefit of a shared correction.} Left, the predicted reduction in squared batch-mean error becomes positive above $m=2.26$ positions (pooled moments). Right, each point gives the ratio of uncorrected to corrected replay error after 40 SGD steps at $m=64$. All ratios exceed one (Table~\ref{tab:windows}). The batch calculation predicts the sign of the change in $S_m$, not the magnitude of the change in $J$.}
\label{fig:shared}
\end{figure*}
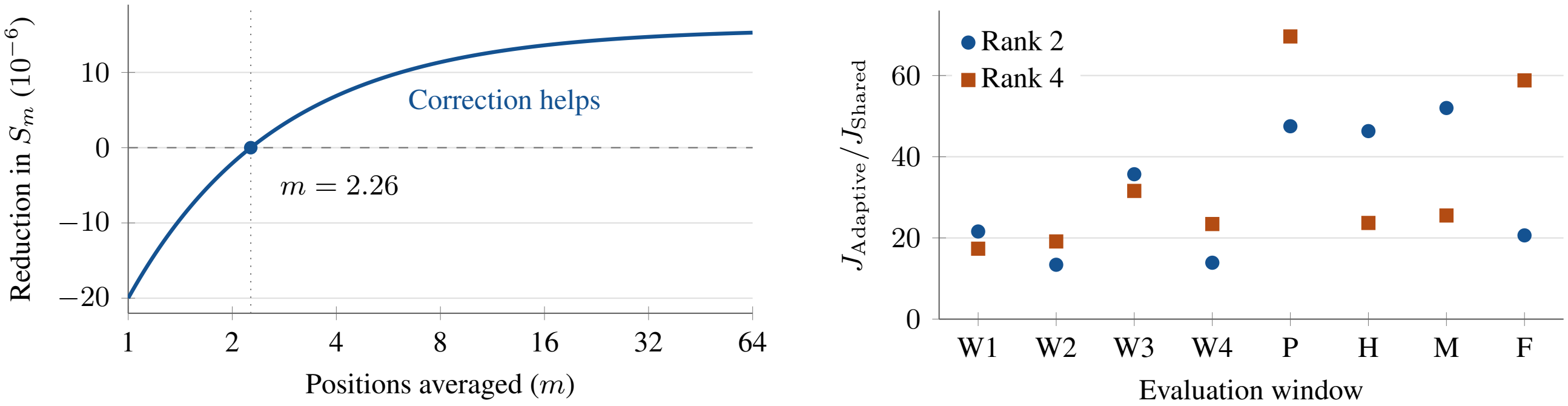

Consider two training positions with gradient errors $r$ and $-r$ at the final hidden state. If the only trainable parameter is a bias added to both states, its gradient error is their average, which is zero. Now suppose we improve both reconstructions so that each error is $r/2$. The squared error at each position falls by 75\%, yet the bias gradient now has error $r/2$. \emph{The individual errors are smaller, but they point in the same direction.}

The same issue arises for other parameters, although each position can now contribute differently. To see how, let $G_i=\partial h_i/\partial\theta$ describe how the hidden state responds to a parameter change. At a common parameter value, the chain rule gives the error in the parameter gradient of the soft loss,
\begin{equation}
 g=\frac1n\sum_i G_i^\top r_i .
 \label{eq:param}
\end{equation}
Each position transforms its error through $G_i^\top$ before the errors add up. Squaring each error separately, as $D$ does, hides any cancellation.

Which directions matter most for the predictions we want to preserve? The Fisher matrix $F_e$ measures how sensitive predictions on evaluation prefixes are to each direction in parameter space \citep{martens}. After one small step on the soft loss with learning rate $\eta$ and fixed preconditioner $M$, replay error satisfies
\begin{equation}
 J=\frac{\eta^2}{2}\,g^\top M^\top F_e M g+O(\eta^3).
 \label{eq:fisher}
\end{equation}
Thus two updates of equal length can change predictions by different amounts. The Fisher geometry weights each direction by its effect on predictions near the current model (Appendix~\ref{app:geometry}). This is a local approximation for one step. When the $G_i$ differ, even errors that cancel at the hidden states can persist in the parameter update.

\subsection{When is a shared correction worth storing?}
\label{sec:correction}
Computing every $G_i$ would require backpropagation. We can test for a common error more cheaply at the hidden states. Adding one vector $c$ to every reconstructed mean changes each residual to $r_i-c$. Storing that vector requires dropping some entries, which can make individual errors larger. The next result tells us exactly when this trade improves the average over a random batch.

\begin{proposition}[When to store a shared correction]
\label{prop:shared}
Let $\bar r$ be the mean residual, $B_r=\norm{\bar r}^2$ and $V_r=D-B_r$. For $m$ independent uniform draws of positions $I_j$,
\begin{align}
 S_m(c)&=\E\left\|\frac1m\sum_{j=1}^m(r_{I_j}-c)\right\|^2
 \nonumber\\
 &=\norm{\bar r-c}^2+V_r/m .
 \label{eq:batch}
\end{align}
Write $(B_0,V_0)$ and $(B_1,V_1)$ for the moments before and after pruning entries to make room for $c$. With $Q=\norm{\bar r_1-c}^2$ after quantization, the corrected cache has lower expected squared error of the batch mean if and only if
\begin{equation}
 m(B_0-Q)>V_1-V_0 .
 \label{eq:break}
\end{equation}
\end{proposition}
\begin{proof}
Center the residuals at $\bar r$. Independence makes all cross terms between centered draws vanish, giving Eq.~\eqref{eq:batch}. Comparing $Q+V_1/m$ with $B_0+V_0/m$ gives Eq.~\eqref{eq:break}.
\end{proof}
Averaging $m$ independent errors divides their variance by $m$ but \emph{leaves their common component intact}. In Eq.~\eqref{eq:break}, $B_0-Q$ is the squared bias we remove and $V_1-V_0$ is the extra variance we incur to free space. We can measure both before training. The test tells us whether the correction improves the batch mean. Equation~\eqref{eq:param} explains why the effect on the trained student still needs to be measured.

\paragraph{Implementation.}
To free space, \shared{} reverts positions to the initial student's predictions in order of increasing error cost per byte. We encode the remaining mean residual with four bits per coordinate and one scale per 64 coordinates. Since the corrected mean need not correspond to a distribution, we add $-c^\top h_i$ directly to the soft loss.

\subsection{One vector cuts replay error twentyfold on Pythia}
Figure~\ref{fig:shared} shows the predicted and measured benefits on Pythia-1B \citep{pythia}. We distill Pythia-1.4B on four WikiText-2 windows \citep{wiki} and four novel excerpts (40 SGD steps, batch size 64, Appendix~\ref{app:pythia}).

\paragraph{When should we store a correction?}
Relative to \signed{}, \ours{} more than halves the average squared error per position, yet its squared bias is over five times as large (Table~\ref{tab:shared}). We therefore reserve 1,152 of 49,152 bytes for a shared correction. Figure~\ref{fig:shared} (left) shows that the predicted benefit becomes positive at \textbf{three positions per batch} using moments averaged over the eight windows. At 64 positions the expected squared error of the batch mean falls by nearly half, even as the average squared error per position rises by 2.1\%.

\paragraph{Does the correction lower replay error?}
With rank-two adapters, uncorrected \ours{} has higher replay error than \signed{} (25.20 versus 3.05 in units of $10^{-6}$). The correction brings our error down to 1.22, a \textbf{20.7-fold reduction}, and beats \signed{} in every window.

After designing the correction on these runs, we retested the files at rank four with a new initialization. Mean replay error fell \textbf{22.7-fold}. Both ranks improved on every window (Figure~\ref{fig:shared}, right).

\paragraph{Choosing before training.}
At ranks one and eight, the batch criterion always chose \shared{}, which ranked first in replay fidelity in \textbf{14 of 16 cases} (Appendix~\ref{app:forecast}).

\paragraph{Does the correction transfer?}
On Qwen2.5-0.5B, $10^3J$ fell from 0.598 to 0.528 on one seed. On DistilGPT2, spending 432 of 32,768 bytes on the correction reduced $10^3J$ by \textbf{66\%}, from 7.72 to 2.65. All six book--seed pairs improved (Appendix~\ref{app:alternative}).

\paragraph{Limitations.}
Decoding requires the initial student. On question answering, encoding took longer than for \topfour{}, while training times were similar. Matching \full{} can reproduce its mistakes (Appendix~\ref{app:numbers}). An alternative allocation rule further reduces replay error, with gains that vary across seeds (Appendix~\ref{app:jscheck}).

\section{Conclusion and Outlook}
\label{sec:discussion}
\ours{} values each stored probability by \emph{how much it changes the student's learning signal}. To our knowledge, \ours{} is the first offline distillation method to use the same hidden-state gradient error to select token records and allocate a fixed storage budget across an entire corpus.

At equal storage on Qwen2.5-1.5B, \ours{} cuts replay error by \textbf{77\%} relative to \renormfour{}. Compared with \tailfour{}, it reproduces \textbf{909 more of 2,880 translations} from full distillation. On Pythia-1B, a single shared correction reduces replay error \textbf{20.7-fold} relative to uncorrected \ours{}.

More broadly, we can compress supervision by asking how it shapes learning. The geometry of the student's output vectors tells us which changes in probability matter at each position. Across positions, opposing errors can cancel. Errors that point in the same direction can persist through averaging, making a single correction worth storing. An open question is how to adapt the cache as the student's output geometry evolves.

\clearpage
\section*{Impact Statement}
Offline distillation lets researchers reuse predictions from a large teacher across many training runs. Smaller caches could make such experiments more accessible when storage or data transfer is a constraint.

A student that closely reproduces full distillation may also reproduce the teacher's biases or factual errors. For example, our numerical experiments show that students can agree even when their answers are wrong. Applications should therefore evaluate accuracy and potential harms on the intended population separately from agreement with a reference model.

Compression provides no privacy guarantee. The stored token identities and probabilities may reveal sensitive information about the training text. Anyone sharing a cache should review the permissions governing the underlying data and model outputs and apply appropriate access controls.

\section*{Code Availability}
The code is available at \url{https://github.com/chimeraki/ADAPTIVE}. The repository includes the encoder, decoder, shared correction, a CPU example and tests of the gradient and storage guarantees.

\section*{AI Disclosure Statement}
The author developed the main idea, conceptual framework and original theory without AI assistance. The author used \mbox{ChatGPT Codex} to help search the literature, select comparison baselines, write code, run and analyze experiments, check derivations, and draft and revise the manuscript. The author also used \mbox{ChatGPT Codex} to help develop the Fisher bound in Appendix~\ref{app:jsbound} and the analyses of fixed and random training schedules in Appendices~\ref{app:forecast}, \ref{app:conditional} and~\ref{app:kernel}.

Verification included comparing gradients with dense calculations, checking allocations by exhaustive search on small instances, testing loss bounds on saved checkpoints and recomputing metrics from experimental records. \mbox{ChatGPT Codex} also assisted with these checks.

\bibliographystyle{icml2027}
\bibliography{references}

\begin{thebibliography}{53}
\providecommand{\natexlab}[1]{#1}
\providecommand{\url}[1]{\texttt{#1}}
\expandafter\ifx\csname urlstyle\endcsname\relax
  \providecommand{\doi}[1]{doi: #1}\else
  \providecommand{\doi}{doi: \begingroup \urlstyle{rm}\Url}\fi

\bibitem[Agarwal et~al.(2024)Agarwal, Vieillard, Zhou, Stanczyk, Ramos, Geist,
  and Bachem]{agarwal}
Agarwal, R., Vieillard, N., Zhou, Y., Stanczyk, P., Ramos, S., Geist, M., and
  Bachem, O.
\newblock {\href{https://arxiv.org/abs/2306.13649}{On-Policy Distillation of
  Language Models: Learning from Self-Generated Mistakes}}.
\newblock In \emph{ICLR}, 2024.

\bibitem[Alistarh et~al.(2017)Alistarh, Grubic, Li, Tomioka, and
  Vojnovic]{qsgd}
Alistarh, D., Grubic, D., Li, J., Tomioka, R., and Vojnovic, M.
\newblock {\href{https://arxiv.org/abs/1610.02132}{QSGD:
  Communication-Efficient SGD via Gradient Quantization and Encoding}}.
\newblock In \emph{NeurIPS}, 2017.

\bibitem[Anshumann et~al.(2025)Anshumann, Zaidi, Kedia, Ahn, Kwon, Lee, Lee,
  and Lee]{ansh}
Anshumann, Zaidi, M.~A., Kedia, A., Ahn, J., Kwon, T., Lee, K., Lee, H., and
  Lee, J.
\newblock {\href{https://aclanthology.org/2025.acl-long.885/}{Sparse Logit
  Sampling: Accelerating Knowledge Distillation in {LLM}s}}.
\newblock In \emph{ACL}, 2025.

\bibitem[Ba et~al.(2016)Ba, Kiros, and Hinton]{layernorm}
Ba, J.~L., Kiros, J.~R., and Hinton, G.~E.
\newblock {\href{https://arxiv.org/abs/1607.06450}{Layer Normalization}}.
\newblock \emph{arXiv preprint arXiv:1607.06450}, 2016.

\bibitem[Banerjee et~al.(2005)Banerjee, Merugu, Dhillon, and Ghosh]{banerjee}
Banerjee, A., Merugu, S., Dhillon, I.~S., and Ghosh, J.
\newblock {\href{https://www.jmlr.org/papers/v6/banerjee05b.html}{Clustering
  with Bregman divergences}}.
\newblock \emph{Journal of Machine Learning Research}, 6\penalty0
  (58):\penalty0 1705--1749, 2005.

\bibitem[Biderman et~al.(2023)Biderman, Schoelkopf, Anthony, Bradley, O'Brien,
  Hallahan, Khan, Purohit, Prashanth, Raff, Skowron, Sutawika, and Van
  Der~Wal]{pythia}
Biderman, S., Schoelkopf, H., Anthony, Q.~G., Bradley, H., O'Brien, K.,
  Hallahan, E., Khan, M.~A., Purohit, S., Prashanth, U.~S., Raff, E., Skowron,
  A., Sutawika, L., and Van Der~Wal, O.
\newblock {\href{https://proceedings.mlr.press/v202/biderman23a.html}{Pythia: A
  Suite for Analyzing Large Language Models Across Training and Scaling}}.
\newblock In \emph{ICML}, 2023.

\bibitem[Busbridge et~al.(2025)Busbridge, Shidani, Weers, Ramapuram, Littwin,
  and Webb]{busbridge}
Busbridge, D., Shidani, A., Weers, F., Ramapuram, J., Littwin, E., and Webb, R.
\newblock
  {\href{https://proceedings.mlr.press/v267/busbridge25a.html}{Distillation
  Scaling Laws}}.
\newblock In \emph{ICML}, pp.\  5977--6045, 2025.

\bibitem[Cazenavette et~al.(2022)Cazenavette, Wang, Torralba, Efros, and
  Zhu]{caz}
Cazenavette, G., Wang, T., Torralba, A., Efros, A.~A., and Zhu, J.-Y.
\newblock {\href{https://arxiv.org/abs/2203.11932}{Dataset Distillation by
  Matching Training Trajectories}}.
\newblock In \emph{CVPR}, 2022.

\bibitem[Cobbe et~al.(2021)Cobbe, Kosaraju, Bavarian, Chen, Jun, Kaiser,
  Plappert, Tworek, Hilton, Nakano, Hesse, and Schulman]{gsm}
Cobbe, K., Kosaraju, V., Bavarian, M., Chen, M., Jun, H., Kaiser, L., Plappert,
  M., Tworek, J., Hilton, J., Nakano, R., Hesse, C., and Schulman, J.
\newblock {\href{https://arxiv.org/abs/2110.14168}{Training Verifiers to Solve
  Math Word Problems}}.
\newblock \emph{arXiv preprint arXiv:2110.14168}, 2021.

\bibitem[Dasgupta et~al.(2026)Dasgupta, Cohn, and Baldwin]{dasgupta}
Dasgupta, S., Cohn, T., and Baldwin, T.
\newblock {\href{https://arxiv.org/abs/2602.20816}{Don't Ignore the Tail:
  Decoupling top-K Probabilities for Efficient Language Model Distillation}}.
\newblock \emph{arXiv preprint arXiv:2602.20816}, 2026.

\bibitem[Furlanello et~al.(2018)Furlanello, Lipton, Tschannen, Itti, and
  Anandkumar]{born}
Furlanello, T., Lipton, Z., Tschannen, M., Itti, L., and Anandkumar, A.
\newblock {\href{https://proceedings.mlr.press/v80/furlanello18a.html}{Born
  Again Neural Networks}}.
\newblock In \emph{ICML}, 2018.

\bibitem[Ghita \& Desai(2026)Ghita and Desai]{ghita}
Ghita, L. and Desai, D.
\newblock {\href{https://arxiv.org/abs/2611.14850}{Effective Teacher Support
  for Reasoning Distillation}}.
\newblock \emph{arXiv preprint arXiv:2611.14850}, 2026.

\bibitem[Gu et~al.(2023)Gu, Dong, Wei, and Huang]{mini}
Gu, Y., Dong, L., Wei, F., and Huang, M.
\newblock {\href{https://arxiv.org/abs/2306.08543}{MiniLLM: On-Policy
  Distillation of Large Language Models}}.
\newblock \emph{arXiv preprint arXiv:2306.08543}, 2023.

\bibitem[He et~al.(2025)He, Ding, Guo, Gong, Qin, and Liu]{he}
He, C., Ding, Y., Guo, J., Gong, R., Qin, H., and Liu, X.
\newblock {\href{https://proceedings.mlr.press/v267/he25c.html}{DA-KD:
  Difficulty-Aware Knowledge Distillation for Efficient Large Language
  Models}}.
\newblock In \emph{ICML}, pp.\  22379--22391, 2025.

\bibitem[Hinton et~al.(2015)Hinton, Vinyals, and Dean]{hinton}
Hinton, G., Vinyals, O., and Dean, J.
\newblock {\href{https://arxiv.org/abs/1503.02531}{Distilling the Knowledge in
  a Neural Network}}.
\newblock \emph{arXiv preprint arXiv:1503.02531}, 2015.

\bibitem[Hu et~al.(2022)Hu, Shen, Wallis, Allen-Zhu, Li, Wang, Wang, and
  Chen]{lora}
Hu, E.~J., Shen, Y., Wallis, P., Allen-Zhu, Z., Li, Y., Wang, S., Wang, L., and
  Chen, W.
\newblock {\href{https://arxiv.org/abs/2106.09685}{LoRA: Low-Rank Adaptation of
  Large Language Models}}.
\newblock In \emph{ICLR}, 2022.

\bibitem[{Hugging Face}(2019)]{distilcheckpoint}
{Hugging Face}.
\newblock {\href{https://huggingface.co/distilbert/distilgpt2}{DistilGPT2 model
  card}}, 2019.

\bibitem[Jin et~al.(2026)Jin, Min, Yang, Wei, Zhou, Kadhe, Baracaldo, and
  Lee]{jin}
Jin, W., Min, T., Yang, Y., Wei, D., Zhou, Y., Kadhe, S.~R., Baracaldo, N., and
  Lee, K.
\newblock {\href{https://proceedings.mlr.press/v306/jin26e.html}{Entropy-Aware
  On-Policy Distillation of Language Models}}.
\newblock In \emph{ICML}, pp.\  53926--53943, 2026.

\bibitem[Karimireddy et~al.(2019)Karimireddy, Rebjock, Stich, and Jaggi]{error}
Karimireddy, S.~P., Rebjock, Q., Stich, S., and Jaggi, M.
\newblock {\href{https://proceedings.mlr.press/v97/karimireddy19a.html}{Error
  Feedback Fixes {S}ign{SGD} and other Gradient Compression Schemes}}.
\newblock In \emph{ICML}, 2019.

\bibitem[Khanbayov \& Kurban(2026)Khanbayov and Kurban]{khan}
Khanbayov, R. and Kurban, H.
\newblock {\href{https://arxiv.org/abs/2610.15589}{The Gradient That Top-k
  Distillation Never Computes}}.
\newblock \emph{arXiv preprint arXiv:2610.15589}, 2026.

\bibitem[Killamsetty et~al.(2021)Killamsetty, S, Ramakrishnan, De, and
  Iyer]{gradmatch}
Killamsetty, K., S, D., Ramakrishnan, G., De, A., and Iyer, R.
\newblock
  {\href{https://proceedings.mlr.press/v139/killamsetty21a.html}{GRAD-MATCH:
  Gradient Matching based Data Subset Selection for Efficient Deep Model
  Training}}.
\newblock In \emph{ICML}, 2021.

\bibitem[Kim \& Rush(2016)Kim and Rush]{kim}
Kim, Y. and Rush, A.~M.
\newblock {\href{https://aclanthology.org/D16-1139}{Sequence-Level Knowledge
  Distillation}}.
\newblock In \emph{EMNLP}, 2016.

\bibitem[Kingma \& Ba(2015)Kingma and Ba]{adam}
Kingma, D.~P. and Ba, J.
\newblock {\href{https://arxiv.org/abs/1412.6980}{Adam: A Method for Stochastic
  Optimization}}.
\newblock In \emph{ICLR}, 2015.

\bibitem[Kinoshita et~al.(2026)Kinoshita, Nishikawa, and Toyoizumi]{kinoshita}
Kinoshita, Y., Nishikawa, N., and Toyoizumi, T.
\newblock {\href{https://proceedings.mlr.press/v306/kinoshita26a.html}{Dataset
  Distillation Efficiently Encodes Low-Dimensional Representations from
  Gradient-Based Learning of Non-Linear Tasks}}.
\newblock In \emph{ICML}, pp.\  59322--59387, 2026.

\bibitem[Krishnagopal \& Ruiz(2023)Krishnagopal and
  Ruiz]{krishnagopal2023graph}
Krishnagopal, S. and Ruiz, L.
\newblock {\href{https://proceedings.mlr.press/v202/krishnagopal23a.html}{Graph
  Neural Tangent Kernel: Convergence on Large Graphs}}.
\newblock In \emph{Proceedings of the 40th International Conference on Machine
  Learning}, volume 202 of \emph{Proceedings of Machine Learning Research},
  pp.\  17827--17841. PMLR, 2023.

\bibitem[Martens(2020)]{martens}
Martens, J.
\newblock {\href{https://jmlr.org/papers/v21/17-678.html}{New Insights and
  Perspectives on the Natural Gradient Method}}.
\newblock \emph{Journal of Machine Learning Research}, 21\penalty0
  (146):\penalty0 1--76, 2020.

\bibitem[Meng et~al.(2026)Meng, Gan, Li, Wang, Ding, Gou, Wu, and Zhao]{meng}
Meng, L., Gan, S., Li, Y., Wang, X., Ding, Z., Gou, D., Wu, Y., and Zhao, Z.
\newblock {\href{https://arxiv.org/abs/2609.34447}{Unbiased Top-$k$ Estimation
  for On-Policy Distillation}}.
\newblock \emph{arXiv preprint arXiv:2609.34447}, 2026.

\bibitem[Menon et~al.(2021)Menon, Rawat, Reddi, Kim, and Kumar]{menon}
Menon, A.~K., Rawat, A.~S., Reddi, S., Kim, S., and Kumar, S.
\newblock {\href{https://proceedings.mlr.press/v139/menon21a.html}{A
  statistical perspective on distillation}}.
\newblock In \emph{ICML}, 2021.

\bibitem[Merity et~al.(2017)Merity, Xiong, Bradbury, and Socher]{wiki}
Merity, S., Xiong, C., Bradbury, J., and Socher, R.
\newblock {\href{https://arxiv.org/abs/1609.07843}{Pointer Sentinel Mixture
  Models}}.
\newblock In \emph{ICLR}, 2017.

\bibitem[Miao et~al.(2026)Miao, Liu, Liu, Bai, and Du]{miao}
Miao, Y., Liu, S., Liu, Y., Bai, Y., and Du, M.
\newblock {\href{https://arxiv.org/abs/2609.34386}{Look Before You Select:
  Rethinking Vocabulary Sparsification in On-Policy Distillation}}.
\newblock \emph{arXiv preprint arXiv:2609.34386}, 2026.

\bibitem[Mirzasoleiman et~al.(2020)Mirzasoleiman, Bilmes, and Leskovec]{craig}
Mirzasoleiman, B., Bilmes, J., and Leskovec, J.
\newblock
  {\href{https://proceedings.mlr.press/v119/mirzasoleiman20a.html}{Coresets for
  Data-efficient Training of Machine Learning Models}}.
\newblock In \emph{ICML}, 2020.

\bibitem[Nielsen(2020)]{nielsen}
Nielsen, F.
\newblock {\href{https://doi.org/10.3390/e22101100}{An elementary introduction
  to information geometry}}.
\newblock \emph{Entropy}, 22\penalty0 (10):\penalty0 1100, 2020.

\bibitem[Peng et~al.(2025)Peng, Lv, Bai, Yao, Zhang, Hou, and Li]{peng}
Peng, H., Lv, X., Bai, Y., Yao, Z., Zhang, J., Hou, L., and Li, J.
\newblock {\href{https://aclanthology.org/2025.acl-long.181}{Pre-training
  Distillation for Large Language Models: A Design Space Exploration}}.
\newblock In \emph{ACL}, 2025.

\bibitem[Popovi{\'c}(2015)]{chrf}
Popovi{\'c}, M.
\newblock {\href{https://aclanthology.org/W15-3049}{chr{F}: character n-gram
  {F}-score for automatic {MT} evaluation}}.
\newblock In \emph{WMT}, 2015.

\bibitem[{Qwen Team}(2024)]{qwen}
{Qwen Team}.
\newblock {\href{https://arxiv.org/abs/2412.15115}{Qwen2.5 Technical Report}}.
\newblock \emph{arXiv preprint arXiv:2412.15115}, 2024.

\bibitem[Radford et~al.(2019)Radford, Wu, Child, Luan, Amodei, and
  Sutskever]{gpttwobase}
Radford, A., Wu, J., Child, R., Luan, D., Amodei, D., and Sutskever, I.
\newblock
  {\href{https://cdn.openai.com/better-language-models/language_models_are_unsupervised_multitask_learners.pdf}{Language
  Models are Unsupervised Multitask Learners}}.
\newblock Technical report, OpenAI, 2019.

\bibitem[Rajpurkar et~al.(2016)Rajpurkar, Zhang, Lopyrev, and Liang]{sqbench}
Rajpurkar, P., Zhang, J., Lopyrev, K., and Liang, P.
\newblock {\href{https://aclanthology.org/D16-1264/}{SQuAD: 100,000+ Questions
  for Machine Comprehension of Text}}.
\newblock In \emph{EMNLP}, pp.\  2383--2392, 2016.

\bibitem[Ryskulov et~al.(2026)Ryskulov, Garc{\'i}a-Ferrero, Montero, Jansen,
  Hashemi, Garcia, Tiene, and Or{\'u}s]{rys}
Ryskulov, B., Garc{\'i}a-Ferrero, I., Montero, D., Jansen, D., Hashemi, A.,
  Garcia, J.~R., Tiene, A., and Or{\'u}s, R.
\newblock {\href{https://arxiv.org/abs/2608.03796}{Efficient Knowledge
  Distillation for LLMs: Offline Top-K Logits and a Fused Chunked KL Loss}}.
\newblock \emph{arXiv preprint arXiv:2608.03796}, 2026.

\bibitem[Shlezinger et~al.(2019)Shlezinger, Eldar, and Rodrigues]{task}
Shlezinger, N., Eldar, Y.~C., and Rodrigues, M. R.~D.
\newblock {\href{https://arxiv.org/abs/1807.08305}{Hardware-Limited Task-Based
  Quantization}}.
\newblock \emph{IEEE Transactions on Signal Processing}, 67\penalty0
  (20):\penalty0 5223--5238, 2019.

\bibitem[Shoham \& Gersho(1988)Shoham and Gersho]{shoham}
Shoham, Y. and Gersho, A.
\newblock {\href{https://doi.org/10.1109/29.90373}{Efficient bit allocation for
  an arbitrary set of quantizers}}.
\newblock \emph{IEEE Transactions on Acoustics, Speech, and Signal Processing},
  36\penalty0 (9):\penalty0 1445--1453, 1988.

\bibitem[Stanton et~al.(2021)Stanton, Izmailov, Kirichenko, Alemi, and
  Wilson]{stanton}
Stanton, S., Izmailov, P., Kirichenko, P., Alemi, A.~A., and Wilson, A.~G.
\newblock {\href{https://arxiv.org/abs/2106.05945}{Does Knowledge Distillation
  Really Work?}}
\newblock In \emph{NeurIPS}, 2021.

\bibitem[Tan et~al.(2019)Tan, Ren, He, Qin, Zhao, and Liu]{tan}
Tan, X., Ren, Y., He, D., Qin, T., Zhao, Z., and Liu, T.-Y.
\newblock {\href{https://arxiv.org/abs/1902.10461}{Multilingual Neural Machine
  Translation with Knowledge Distillation}}.
\newblock In \emph{ICLR}, 2019.

\bibitem[Taneja(2005)]{taneja}
Taneja, I.~J.
\newblock {\href{https://arxiv.org/abs/math/0501303}{Inequalities Among
  Symmetric Divergence Measures and Their Refinement}}.
\newblock \emph{arXiv preprint math/0501303}, 2005.

\bibitem[Tavor et~al.(2026)Tavor, Ebenspanger, Cnaan, and Geva]{tavor}
Tavor, A., Ebenspanger, I., Cnaan, N., and Geva, M.
\newblock {\href{https://arxiv.org/abs/2602.01395}{Rethinking Selective
  Knowledge Distillation}}.
\newblock \emph{arXiv preprint arXiv:2602.01395}, 2026.

\bibitem[Tiedemann(2012)]{opus}
Tiedemann, J.
\newblock {\href{https://aclanthology.org/L12-1246}{Parallel Data, Tools and
  Interfaces in {OPUS}}}.
\newblock In \emph{LREC}, 2012.

\bibitem[Wainwright \& Jordan(2008)Wainwright and Jordan]{wj}
Wainwright, M.~J. and Jordan, M.~I.
\newblock {\href{https://doi.org/10.1561/2200000001}{Graphical Models,
  Exponential Families, and Variational Inference}}.
\newblock \emph{Foundations and Trends in Machine Learning}, 1\penalty0
  (1--2):\penalty0 1--305, 2008.

\bibitem[Wang et~al.(2021)Wang, Yan, Meng, and Zhou]{wang}
Wang, F., Yan, J., Meng, F., and Zhou, J.
\newblock {\href{https://aclanthology.org/2021.acl-long.504}{Selective
  Knowledge Distillation for Neural Machine Translation}}.
\newblock In \emph{ACL}, 2021.

\bibitem[Xiong et~al.(2026)Xiong, Zhou, Liu, Dou, and Wu]{xiong}
Xiong, J., Zhou, J., Liu, L., Dou, D., and Wu, H.
\newblock {\href{https://arxiv.org/abs/2612.26111}{Direction-Stratified
  Distillation: Directional Supervision and Gradient Concentration in On-Policy
  Distillation}}.
\newblock \emph{arXiv preprint arXiv:2612.26111}, 2026.

\bibitem[Yang et~al.(2026)Yang, Xing, Dai, Liu, Chen, and Zang]{yang}
Yang, P., Xing, L., Dai, X., Liu, Z., Chen, K., and Zang, Y.
\newblock {\href{https://arxiv.org/abs/2610.04882}{ResOPD: Tail Residualization
  for Sparse On-Policy Distillation}}.
\newblock \emph{arXiv preprint arXiv:2610.04882}, 2026.

\bibitem[Zhang \& Sennrich(2019)Zhang and Sennrich]{rmsnorm}
Zhang, B. and Sennrich, R.
\newblock {\href{https://arxiv.org/abs/1910.07467}{Root Mean Square Layer
  Normalization}}.
\newblock In \emph{NeurIPS}, 2019.

\bibitem[Zhang \& Li(2026)Zhang and Li]{dwe}
Zhang, Y. and Li, Y.
\newblock {\href{https://arxiv.org/abs/2611.27131}{Distillation with Errors:
  Sparse Unbiased Backpropagation for Knowledge Distillation}}.
\newblock \emph{arXiv preprint arXiv:2611.27131}, 2026.

\bibitem[Zhao et~al.(2021)Zhao, Mopuri, and Bilen]{zhao}
Zhao, B., Mopuri, K.~R., and Bilen, H.
\newblock {\href{https://arxiv.org/abs/2006.05929}{Dataset Condensation with
  Gradient Matching}}.
\newblock In \emph{ICLR}, 2021.

\bibitem[Zinkevich(2003)]{zinkevichdomain}
Zinkevich, M.
\newblock
  {\href{https://www.cs.cmu.edu/~maz/publications/techconvex.pdf}{Online Convex
  Programming and Generalized Infinitesimal Gradient Ascent}}.
\newblock Technical Report CMU-CS-03-110, Carnegie Mellon University, 2003.

\end{thebibliography}
\clearpage
\appendix
\onecolumn
\section{From Compression Error to Prediction Error}\label{app:geometry}

How does a gradient error change predictions? We follow one update, then bound how far two runs can drift apart.

\subsection{The Fisher metric along a logit segment}
At a fixed prefix let $z,z+\delta$ be two logit vectors, $p_s=\softmax(z+s\delta)$ for $s\in[0,1]$, and $C(p)=\operatorname{diag}(p)-pp^\top$ the logit Fisher. Since $p_1-p_0$ sums to zero, the log normalizers in Eq.~\eqref{eq:replay} cancel. Integrating $\partial_s p_s=C(p_s)\delta$ gives
\begin{equation}
 j(p_0,p_1)=\tfrac12(p_1-p_0)^\top\delta
 =\tfrac12\int_0^1\delta^\top C(p_s)\delta\,ds.
 \label{eq:integral}
\end{equation}
This symmetrized Bregman identity \citep{banerjee,nielsen} integrates logit variance along a straight segment. It is invariant to a common logit shift and generally differs from squared geodesic distance.

For Eq.~\eqref{eq:fisher}, take one full-batch step per objective from the same parameters with $\lambda=1$ and fixed linear preconditioner $M$. Assume smooth logits with bounded derivatives near both updates and finitely many evaluation prefixes. With initial logit Jacobian $L_x$, the parameter difference $-\eta Mg$ gives a logit difference $-\eta L_xMg+O(\eta^2)$. The covariance along the segment changes by $O(\eta)$. Averaging Eq.~\eqref{eq:integral} now gives Eq.~\eqref{eq:fisher} with $F_e=\E_x[L_x^\top C(p(x))L_x]$. Mixing in labels multiplies the leading term by $\lambda^2$.

\subsection{A bound for coupled gradient descent}
\begin{proposition}\label{prop:finite}
Consider plain gradient descent from a common initialization with step sizes $\eta_j\geq0$ and common batches of $b$ positions whose marginals are uniform. Suppose the full update map at step $j$ is $L_j$-Lipschitz and the stacked batch representation Jacobian at the compressed iterate has operator norm at most $K_j\sqrt b$, with deterministic bounds. Then
\[
 \left(\E\norm{\theta_k-\widehat\theta_k}^2\right)^{1/2}
 \leq\lambda\sqrt D\sum_{j<k}\eta_j K_j\prod_{j<l<k}L_l .
\]
\end{proposition}
\begin{proof}
To separate the effects of earlier errors from the current one, evaluate the full update at the compressed iterate. Its distance to the full trajectory is at most $L_j$ times the previous distance. By Eq.~\eqref{eq:param} the remaining discrepancy is at most
$\lambda\eta_j K_j(b^{-1}\sum_{i\in B_j}\norm{r_i}^2)^{1/2}$. Uniform marginals make the expectation of the squared batch residual norm divided by $b$ equal to $D$. The triangle inequality in $L^2$ and induction give the result.
\end{proof}
Two limitations matter here. The constants can grow with the training horizon, and the argument assumes a fixed batch size and plain gradient descent. Our Qwen runs use clipped Adam and variable numbers of supervised positions.

\subsection{Common and centered residuals}\label{app:shared}
Stack the $r_i$ into $r\in\R^{nd}$. Let $P$ be the orthogonal projector onto vectors with identical blocks and $P^\perp=I-P$. For $a,b\geq0$ and linear maps $A$ into a nontrivial Euclidean space,
\[
 \sup_{\norm{AP}_{\rm op}\leq a,\ \norm{AP^\perp}_{\rm op}\leq b}
 \norm{Ar/\sqrt n}=a\sqrt{B_r}+b\sqrt{V_r}.
\]
The two components of $r/\sqrt n$ have lengths $\sqrt{B_r}$ and $\sqrt{V_r}$, so the triangle inequality gives the upper bound. Equality follows by mapping the unit vectors along the two nonzero components to a common unit vector with lengths $a$ and $b$, respectively, and annihilating the remaining directions. Zero components can be omitted. For the one-step calculation, $A=F_e^{1/2}M G^\top/\sqrt n$ with $G$ the stacked training Jacobian.

Subtracting $c$ from every residual leaves $V_r$ fixed and replaces $B_r$ by $\norm{\bar r-c}^2$. Thus $c=\bar r$ minimizes the displayed supremum. In Eq.~\eqref{eq:batch}, expanding each $r_{I_j}-c$ around $\bar r$ removes cross terms by independence and gives the same minimizer. Applying the same fixed linear map to every residual preserves the argument. Position-dependent maps may change the minimizer.

\clearpage
\section{Encoding, Decoding, and Storage}\label{app:codec}
\subsection{Record layout and reconstruction}
Each position starts with a one-byte header. The decoder can therefore tell how many three-byte entries to read before moving to the next position. The header $k+16q_\alpha$ encodes the count and $q_\alpha=15\widehat\alpha\in\{0,\ldots,15\}$. Each of the next $k$ little-endian 24-bit words stores a token ID in its low bits and a probability in its high bits (18 and six bits for Qwen, 16 and eight for Pythia). With $q$ probability bits, we store $\operatorname{round}((2^q-1)\sqrt{t_v})$. Decoding divides by $2^q-1$, squares and renormalizes if the selected masses sum to more than one.
The decoder obtains the two tail means in Eq.~\eqref{eq:tail} by subtraction,
\[
 a=\frac{\sum_{v=1}^V e_v-\sum_{v\in S} e_v}{V-|S|}, \qquad
 v_s=\frac{E^\top s-\sum_{v\in S}s_v e_v}{1-\sum_{v\in S}s_v}.
\]
When omitted student mass is at most $10^{-5}$ we set $v_s=a$ for stability. Storage includes headers and shared corrections. It excludes the ordered prefixes, prediction mask, tokenizer, initial checkpoint, filesystem metadata and workspace. Keeping all FP32 means locally costs $4nd$ bytes (74,754,048 for the 1.5B study). Decoding subsets saves memory but requires running the initial student on those prefixes.

\subsection{Allocation bound and computational cost}\label{app:allocation}
\begin{proposition}
Let $U_\star$ denote the minimum in Eq.~\eqref{eq:allocate}. For $\gamma\geq0$,
\[
 L(\gamma)=\sum_i\min_k\{d_i(k)+\gamma k\}-\gamma C\ \leq\ U_\star .
\]
The relaxation allowing a mixture of counts at each position has an optimum with at most one fractional position. If it takes a fraction $f$ of an edge from $x$ to $y$ at position $i$, rounding down yields a feasible cost at most $L(\gamma)+f[d_i(x)-d_i(y)]$ at the optimal price $\gamma$.
\end{proposition}
\begin{proof}
Adding $\gamma(\sum_i k_i-C)$ cannot increase any feasible cost. Minimizing separately gives the lower bound. The lower convex envelope minimizes distortion at each expected count. Only decreasing edges are useful. Sort them by decreasing savings per entry, breaking ties in within-position order. Take whole edges until the next would exceed capacity, then a fraction of that edge. At its slope magnitude $\gamma$ each chosen vertex minimizes the priced cost and the fractional endpoints tie. If all improvements fit, set $\gamma=0$. Thus the relaxed cost is $L(\gamma)$ and rounding down loses only the fractional saving.
\end{proof}
With the remaining budget we repeatedly take the largest improvement at any one position that still fits. With maximum count $K=15$, the encoder computes the two dense means, selects the supports, and uses prefix sums for $O(Kd)$ additional work per position. The hull construction and sort take $O(nK\log(nK))$ time and $O(nK)$ storage for the candidate costs and records. The reported relative gap is $(U-L)/U$ for final cost $U>0$. For \ours{} with $L>0$, the worst-case change in a soft-loss gap over a fixed hidden-state ball is at most $\sqrt{U/L}$ times the optimum among these records, by Eq.~\eqref{eq:uniform}.

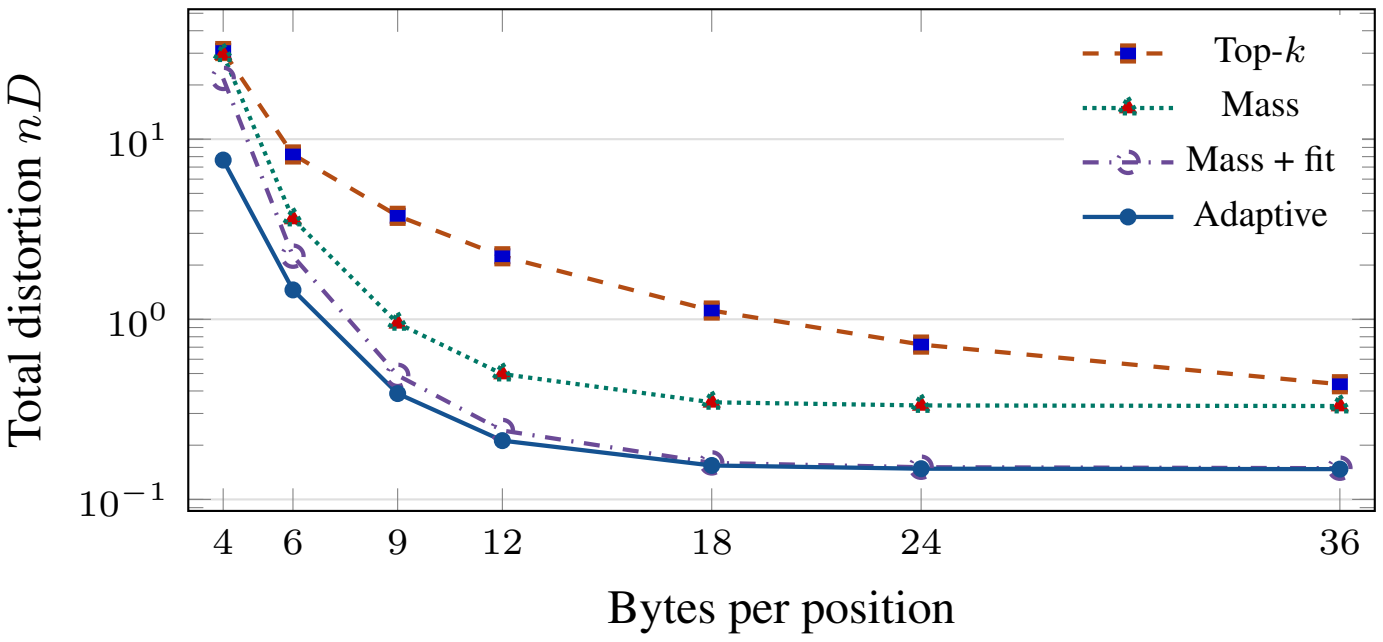
\begin{figure}[h]
\centering
\begin{minipage}[c]{.55\linewidth}
\centering
\begin{tikzpicture}
\begin{semilogyaxis}[width=\linewidth,height=4.9cm,xmin=3,xmax=37,xtick={4,6,9,12,18,24,36},ymode=log,log basis y=10,
xlabel={Bytes per position},ylabel={Total distortion $nD$},
legend style={draw=none,font=\scriptsize,at={(.99,.99)},anchor=north east,fill=white},tick label style={font=\scriptsize},label style={font=\small},ymajorgrids=true,grid style={gray!25}]
\addplot+[burnt,mark=square*,dashed,thick,mark size=1.5pt] coordinates {(4,30.851) (6,8.2251) (9,3.7538) (12,2.238) (18,1.1185) (24,0.72381) (36,0.43594)};
\addlegendentry{Top-$k$}
\addplot+[pine,mark=triangle*,densely dotted,thick] coordinates {(4,29.469) (6,3.6053) (9,0.94987) (12,0.49668) (18,0.34605) (24,0.33245) (36,0.33)};
\addlegendentry{Mass}
\addplot+[vio,mark=o,dashdotted,thick] coordinates {(4,21.747) (6,2.2417) (9,0.48833) (12,0.24127) (18,0.15949) (24,0.1509) (36,0.14906)};
\addlegendentry{Mass + fit}
\addplot+[inkblue,mark=*,mark size=1.2pt,thick] coordinates {(4,7.6566) (6,1.4556) (9,0.387) (12,0.21204) (18,0.1543) (24,0.14806) (36,0.1473)};
\addlegendentry{Adaptive}
\end{semilogyaxis}
\end{tikzpicture}
\end{minipage}\hfill
\begin{minipage}[c]{.42\linewidth}
\caption{\textbf{Storage and distortion before training.} We sum squared errors over the 6,009 training positions of the three 0.5B tasks. Top-$k$ uses the largest fixed count that fits the budget. All other curves include the header. The 12-byte CPU allocation reaches the cap of 15 at 222 positions. The GPU training cache reaches it at 221. Both omit explicit entries at 150 positions. Gains diminish as the count cap and probability quantization limit further reconstruction accuracy.}
\label{fig:rate}
\end{minipage}
\end{figure}

\clearpage
\section{Translation Experiments}\label{app:qwen}

\subsection{Data and evaluation}
The two translation studies use disjoint prompts so that the larger student provides a separate test of the cache. We use the German--English, English--French, and English--Spanish portions of \href{https://huggingface.co/datasets/Helsinki-NLP/opus_books}{OPUS Books}, in the directions DE$\to$EN, FR$\to$EN, and EN$\to$ES. We shuffle the sentence pairs in each direction using Python seeds 17243, 17244, and 17245, respectively. We retain pairs with 3--12 whitespace-separated words and at least eight letters on each side. We lowercase and remove nonletters for duplicate detection. We exclude pairs whose normalized sides are identical or for which either side has already appeared in that direction. We do not deduplicate across directions or hold out entire books.

We use the same instruction in all three directions, \emph{Translate from [source language] to [target language]. Output only the translation.} The source sentence follows on a new line. We wrap the message in Qwen chat delimiters, append the assistant prefix, and use the translated text followed by the chat end marker as the target. The target contains 5--15 tokens including the end marker, and the combined sequence has at most 56 tokens. We right-pad sequences and compute loss only on shifted response positions. The teacher provides targets on training prefixes only.

To keep the two studies disjoint, we assign the first 448 eligible pairs in each direction to the 0.5B study and the next 800 to the 1.5B study. In order, the training, validation and test splits contain 192, 64 and 192 pairs for the smaller student and 384, 96 and 320 for the larger one. We verified that all 2,400 later prompts were unique and absent from the first study. Short sentences and a single literary reference limit extrapolation to other translation domains. The pretrained models may have encountered these texts.

\subsection{Adaptation and validation}
We add $BA$ to each adapted weight matrix, without dropout or an additional multiplier. The entries of $A$ are independent zero-mean Gaussian draws with variance equal to the inverse input width, and $B$ starts at zero. We recompute all hidden states in the last two blocks, including prompt positions. Adam uses $(\beta_1,\beta_2)=(0.9,0.999)$, $\epsilon=10^{-8}$, no weight decay, and gradient clipping at norm one. Each batch contains eight sentences. A generator seeded with the run seed plus 581 supplies a fresh permutation each epoch. The same permutations apply to all methods within a paired run.

\paragraph{Qwen2.5-0.5B.}
A label-only pilot on German--English validation data (seed 4100) used learning rates 0.0001, 0.0003, 0.001, and 0.003. The largest rate performed best, so we extended the search to 0.002, 0.004, 0.006, and 0.01. We used 0.004 for all main runs with seeds 4101--4103. The three directions contain 1,861, 1,972, and 2,176 training positions. Their \ours{} files occupy 22,330, 23,662, and 26,110 bytes, respectively. The three seeds give a total of 18,330 held-out prediction positions with repeated texts.

\paragraph{Qwen2.5-1.5B.}
A separate label-only pilot (seed 6200) yielded validation perplexities of 15.64, 14.31, and 13.79 after 36 updates at rates 0.0003, 0.001, and 0.003. We used 0.003 for all arms. We measure replay at step 288 for every seed. For task metrics, we choose among steps 36, 144 and 288 by minimizing validation content perplexity. We ran seed 6201 first and added seeds 6202 and 6203 after inspecting its results. The repeated runs share the same prompts.

\subsection{Baseline implementations}
\topfour{} stores no header. For a given support its tail is Eq.~\eqref{eq:tail} with $\alpha=1$. \signed{} encodes the four largest absolute differences $t_v-s_v$ as signed square roots rounded after scaling by 31 on Qwen or 127 on Pythia. It adds the decoded signed differences to the initial student. These edits need not sum to zero. We use their contribution to the mean directly in the linear term of Eq.~\eqref{eq:loss}, keeping the log normalizer unchanged. A common translation of all $e_v$ by $a$ leaves normalized moment differences unchanged, but changes the moment of an edit of total mass $s$ by $sa$.

\draws{} sorts teacher probabilities in descending order. For each position, a single independent $u\sim\mathrm{Unif}[0,1)$ defines the $k$ cumulative distribution queries $(j+u)/k$, $j=0,\ldots,k-1$. The estimate is the empirical mean embedding of those draws. The shared offset distinguishes this comparator from independent sampling. To pack five or six 18-bit IDs at 12 bytes per position, we use $k_i=\lfloor96(i+1)/18\rfloor-\lfloor96i/18\rfloor$ at zero-based index $i$. The fixed draw sequence is reused across seeds.

\clearpage
\section{Generation, Uncertainty, and Numerical Checks}\label{app:generation}
\subsection{Paired evaluation of the 1.5B student}
We decode greedily from the source prompt until a chat-end or text-end symbol appears or we reach 20 tokens. We compute corpus chrF with SacreBLEU 2.5.1, character orders 1--6 and $\beta=2$, separately for each direction and seed. 

Only 1.46\% of \ours{} outputs emit a stop symbol within 20 tokens. The comparison therefore mostly measures agreement on the first 20 tokens. To check whether the result depends on continuing beyond the first sentence, we cut each decoded output at the first period, question mark, exclamation mark, corresponding full-width punctuation, or newline. We retain the punctuation and strip surrounding whitespace. If no boundary appears, we keep the entire output. This rule can truncate abbreviations. Agreement still favors \ours{} in all nine direction--seed pairs (89.2\% versus 72.8\% overall).

\begin{table}[h]
\centering\small
\caption{\textbf{Variation across training seeds.} Corpus chrF is averaged over directions. All validation-selected checkpoints are at step 288 except Labels for seeds 6202 and 6203, which select step 144. $J$ and its local Fisher approximation $\bar q$ are in units of $10^{-3}$ at the common 288-step endpoint.}
\label{tab:seeds}
\begin{tabular*}{.95\linewidth}{@{\extracolsep{\fill}}lrrrrrrrrr@{}}
\toprule
 & \multicolumn{5}{c}{Corpus chrF} & \multicolumn{2}{c}{\topfour{}} & \multicolumn{2}{c}{\ours{}}\\
\cmidrule(lr){2-6}\cmidrule(lr){7-8}\cmidrule(l){9-10}
Seed & Labels & Self & \full{} & \topfour{} & \ours{} & $J$ & $\bar q$ & $J$ & $\bar q$\\
\midrule
6201 & 25.96 & 23.50 & 29.83 & 29.95 & 29.96 & 4.180 & 4.138 & 0.236 & 0.235\\
6202 & 26.04 & 23.93 & 29.69 & 29.44 & 29.89 & 3.917 & 3.928 & 0.455 & 0.454\\
6203 & 25.09 & 24.69 & 29.71 & 29.30 & 29.76 & 19.422 & 19.764 & 2.499 & 2.453\\
\bottomrule
\end{tabular*}
\end{table}

We bootstrap prompts within each direction 10,000 times, pairing methods and seeds. We recompute corpus scores in each sample before averaging over directions and seeds. The 2.5th and 97.5th percentiles describe uncertainty across prompts conditional on the fitted models. They exclude variation across new training corpora or initializations. The interval for $J_{\rm Adaptive}/J_{\rm Top\text{-}4}$ is $[0.114,0.118]$. For the ratio of validation-selected test perplexities, the intervals for \ours{} relative to Labels, \topfour{}, and \full{} are $[0.965,0.989]$, $[0.9934,0.9969]$, and $[0.9994,1.0006]$, respectively. The chrF difference relative to \full{} has interval $[-0.05,0.30]$.

\subsection{Exact agreement and changes in sentence quality}
Figure~\ref{fig:agreement} requires identical token IDs through step $t$, padding with a common sentinel from the first stop. We also compare decoded strings after stripping surrounding whitespace. Across 960 prompts and three paired seeds, \ours{} matches \full{} on 2,227 outputs and \topfour{} on 1,318, a gain of 31.56 percentage points ($[29.62,33.54]$). Cutting at the first sentence boundary yields 2,569 and 2,098 matches, respectively.

\begin{table}[h]
\centering\small
\caption{\textbf{Effect of the stopping rule.} For each prompt let $\Delta$ be the sentence chrF of the cached model minus that of \full{}, both scored against the reference. Loss and gain average $(-\Delta)_+$ and $(\Delta)_+$ across \emph{all} comparisons. Their sum is the mean absolute change. Corpus chrF is computed separately.}
\label{tab:quality}
\begin{tabular*}{.98\linewidth}{@{\extracolsep{\fill}}llrrrrrrr@{}}
\toprule
Stopping rule & Cache & Corpus chrF & Matches (\%) & Lower & Higher & Loss & Gain & Mean $|\Delta|$\\
\midrule
20-token limit & \topfour{} & 29.56 & 45.8 & 771 & 735 & 1.61 & 1.44 & 3.05\\
 & \ours{} & 29.87 & 77.3 & 294 & 332 & 0.55 & 0.63 & 1.18\\
First boundary & \topfour{} & 29.69 & 72.8 & 392 & 388 & 1.34 & 1.24 & 2.58\\
 & \ours{} & 29.92 & 89.2 & 145 & 163 & 0.42 & 0.53 & 0.95\\
\bottomrule
\end{tabular*}
\end{table}

The paired reduction in mean absolute sentence-score change is 1.87 chrF points ($[1.64,2.12]$) and 1.63 ($[1.36,1.90]$) under the original and boundary rules, respectively. At the boundary the corpus gain over Labels remains 4.01 points ($[3.24,4.80]$). String agreement, sentence changes, and the alternative stopping rule are exploratory analyses of the same generations.

\subsection{Local Fisher approximation}
For each observed endpoint logit displacement $\delta$, set $q=\delta^\top C(p_F)\delta/2$. The relative discrepancy $|\bar q/J-1|$ is 1.53\% for \ours{} and 1.13\% for \topfour{} (Table~\ref{tab:seeds}). Taking absolute errors before averaging yields $\E|q-j|/J$ of 4.2\% and 10.2\%, respectively. This check requires both trained models and cannot predict their separation before training.

\clearpage
\section{Reuse and Robustness of the Translation Caches}
\label{app:selection}
\subsection{Validation-based configuration selection}
We ask whether differences in replay error affect which hyperparameters a researcher would choose. We crossed ranks four and eight with the two best nonzero rates from the expanded label-only sweep (0.002 and 0.004). We fixed this exploratory grid before fitting the remaining configurations. Rank four at 0.004 reproduces all original per-prompt metrics. Each direction and seed defines one search with the same 64 validation sentences across seeds.

For each cache we choose the configuration with the lowest validation content loss per token. We break ties by lower rank and then lower learning rate. We compare both the winner and all six pairwise rankings with \full{}. Table~\ref{tab:grid} evaluates both students at the configuration chosen by the cache. To quantify uncertainty conditional on the fitted models, we resample 192 test prompts per direction with replacement 10,000 times, keeping configurations, methods and seeds together.

\begin{table}[h]
\centering\small
\caption{\textbf{Test performance in the adapter search.} Selected PPL evaluates each cache at its own validation winner. Transfer PPL evaluates \full{} at that choice. The last four columns show $10^3J$ by rank $r$ and learning rate $\eta$, pooled over directions and seeds. File sizes sum the three supervision files, each stored once.}
\label{tab:grid}
\begin{tabular*}{.98\linewidth}{@{\extracolsep{\fill}}lrrrrrrr@{}}
\toprule
 & &\multicolumn{2}{c}{Test PPL}&\multicolumn{2}{c}{$r=4$}&\multicolumn{2}{c}{$r=8$}\\
\cmidrule(lr){3-4}\cmidrule(lr){5-6}\cmidrule(l){7-8}
Method & Bytes & Selected & Transfer & $\eta=.002$ & $\eta=.004$ & $\eta=.002$ & $\eta=.004$\\
\midrule
\full{} & --- & 15.349 & 15.349 & 0.000 & 0.000 & 0.000 & 0.000\\
\topfour{} & 72,108 & 15.351 & 15.349 & 3.410 & 6.611 & 4.166 & 8.181\\
\draws{} & 72,108 & 15.349 & 15.349 & 1.143 & 4.105 & 1.861 & 7.823\\
\ours{} & 72,102 & 15.355 & 15.349 & 0.276 & 0.568 & 0.324 & 0.704\\
\ours{} & 36,048 & 15.357 & 15.349 & 1.558 & 2.905 & 1.811 & 3.623\\
\bottomrule
\end{tabular*}
\end{table}

All four caches identify the nine winners chosen by \full{}. Each adaptive cache also recovers 53 of 54 pairwise preferences, while each baseline recovers all 54. The methods differ more in replay error. At six bytes, \ours{} achieves 0.442 times the error of twelve-byte \topfour{} (paired 95\% prompt interval $[0.434,0.452]$). It beats twelve-byte \draws{} in 24 of 36 fits, lowering pooled $J$ by 34\%. At twelve bytes it beats both baselines in every fit.

\subsection{Results by direction and starting checkpoint}
The 0.5B base model never ranks the stop token first at the reference ending in our main evaluation. We therefore repeated the comparison on Qwen2.5-0.5B-Instruct. We used the same data and teacher, repeated the label-only sweep over 0.0001, 0.0003, 0.001, 0.003, and 0.004, and trained at 0.001 with seed 4101. The pooled $J$ values were 0.000141 for \ours{}, 0.000670 for \topfour{}, and 0.000873 for \draws{}. In this setting Labels achieved a lower perplexity (11.69) than \full{} (12.20) or \ours{} (12.19).

\begin{table}[h]
\centering\small
\caption{\textbf{Translation results by direction.} The 0.5B study reports content perplexity and $10^3 J$. The 1.5B rows report corpus chrF in the left block and $10^3 J$ in the right. The base models use three seeds and the instruction-tuned student uses one.}
\label{tab:direction}
\begin{tabular*}{.99\linewidth}{@{\extracolsep{\fill}}llrrrrrrr@{}}
\toprule
Student & Direction & Labels & Self & \full{} & \topfour{} & \ours{} & $J_{\rm Top\text{-}4}\!\times\!10^3$ & $J_{\rm Adaptive}\!\times\!10^3$\\
\midrule
0.5B & DE--EN & 17.27 & 16.40 & 16.47 & 16.54 & 16.48 & 4.496 & 0.267\\
& FR--EN & 14.16 & 13.78 & 13.99 & 13.96 & 13.98 & 3.401 & 0.184\\
& EN--ES & 16.73 & 16.14 & 16.29 & 16.48 & 16.36 & 11.303 & 1.169\\
0.5B Instruct & DE--EN & 11.41 & 11.59 & 11.47 & 11.52 & 11.47 & 0.396 & 0.064\\
& FR--EN & 10.70 & 11.34 & 11.30 & 11.38 & 11.30 & 0.464 & 0.098\\
& EN--ES & 12.91 & 13.19 & 13.74 & 13.80 & 13.72 & 1.088 & 0.246\\
\midrule
1.5B & DE--EN & 27.06 & 23.97 & 30.85 & 30.74 & 30.75 & 7.432 & 0.897\\
& FR--EN & 32.00 & 29.93 & 35.68 & 35.63 & 36.01 & 7.022 & 0.810\\
& EN--ES & 18.03 & 18.23 & 22.71 & 22.33 & 22.85 & 12.732 & 1.448\\
\bottomrule
\end{tabular*}
\end{table}

At seed 4101 with a 20-token limit, mean corpus chrF on 0.5B base is 20.01 for \ours{}, 19.88 for \full{} and 19.05 for Labels. The advantage over \full{} varies in sign across directions. On 0.5B-Instruct the corresponding scores for \ours{} and \full{} are 35.69 and 35.64.

\clearpage
\section{Shared Correction on Pythia}\label{app:pythia}

\subsection{Training data and adaptation}
The Pythia experiment holds the data and storage fixed while varying the correction. Because the final Pythia-1.4B and Pythia-1B checkpoints share a tokenizer, we can compare their predictions on identical prefixes. For the four WikiText-2 windows, we join raw rows with two newlines, tokenize the first 400,000 characters of each split, and take windows starting at token $10320i$ in train and $2064i$ in test for $i=0,\ldots,3$. For the four novels we use Project Gutenberg IDs 1342, 1661, 2701, and 84. We tokenize the character interval $[200000,360000)$ of each book. Training starts at token zero and evaluation at token 8,256. A block contains 129 tokens and yields 128 next-token predictions. Each window contains 32 training blocks and 16 evaluation blocks, with position indices reset at block boundaries.

The frozen features are the inputs to the last block's parallel attention output and MLP down projections and its residual output before the final layer normalization. We divide each branch input by its root mean square across the training pool. The adapter output is scaled by the median within-position standard deviation of the frozen residual divided by the square root of the rank. Both factors train through the final normalization. Input factors use the initialization in Appendix~\ref{app:qwen}. We sample 64 positions independently with replacement per SGD step. A prior WikiText-2 label-only validation sweep selected a step size of 0.06. The rank-two and rank-four tests use seeds 1701 and 1702, respectively.

\subsection{Storage accounting}
We divide the 1,152 bytes reserved for the correction between 2,048 coefficients (1,024 bytes) and their scales (128 bytes). We group coordinates in blocks of 64. Within each block we divide the maximum absolute value by seven, floor the scale at $10^{-15}$, and round each scaled component to the nearest integer. We add seven and pack two indices per byte. Each scale uses FP32. A pruned record stores the single byte 240, corresponding to zero explicit entries and $\widehat\alpha=1$. This recovers the initial student. We compute the correction after pruning and apply it to every reconstructed mean, including pruned positions. The procedure is a heuristic. The allocation certificate of Appendix~\ref{app:allocation} applies to the original records only.

\begin{table}[h]
\centering\small
\caption{\textbf{Replay error by window.} Values are $10^6 J$ after 40 updates. Within each window the same cache is used at both ranks. The change in rank also changes initialization.}
\label{tab:windows}
\begin{tabular*}{.96\linewidth}{@{\extracolsep{\fill}}lrrrrrr@{}}
\toprule
 &\multicolumn{3}{c}{Rank two}&\multicolumn{3}{c}{Rank four}\\
\cmidrule(lr){2-4}\cmidrule(l){5-7}
Window & \signed{} & \ours{} & \shared{} & \signed{} & \ours{} & \shared{}\\
\midrule
WikiText-2, 1 & 3.65 & 62.29 & 2.89 & 12.81 & 49.96 & 2.88\\
WikiText-2, 2 & 2.45 & 26.38 & 1.97 & 8.55 & 30.72 & 1.61\\
WikiText-2, 3 & 3.44 & 54.33 & 1.52 & 8.45 & 36.71 & 1.16\\
WikiText-2, 4 & 12.25 & 41.25 & 2.97 & 15.39 & 43.63 & 1.86\\
Pride and Prejudice & 0.81 & 2.01 & 0.04 & 0.16 & 5.26 & 0.08\\
Sherlock Holmes & 0.28 & 4.45 & 0.10 & 0.51 & 4.69 & 0.20\\
Moby-Dick & 0.97 & 8.54 & 0.16 & 0.60 & 10.57 & 0.41\\
Frankenstein & 0.56 & 2.38 & 0.12 & 0.29 & 7.31 & 0.12\\
\midrule
Mean & 3.05 & 25.20 & 1.22 & 5.85 & 23.60 & 1.04\\
\bottomrule
\end{tabular*}
\end{table}

\paragraph{Grouped corrections.}
For the follow-up in Appendix~\ref{app:forecast}, we divide each window into $k\in\{1,4,8,16,32\}$ equal contiguous groups. We prune globally to free $1{,}152k$ bytes and then encode a separate mean residual for each group. Boundaries are implicit. At $k=1$ the files match \shared{} byte for byte. At $k=32$ one vector per 128-token block consumes 75\% of the budget.

\subsection{Numerical checks across the experiments}
We streamed frozen layers in FP32 on a 4\,GB GTX 1650 Ti Max-Q. Relative hidden-state errors against Transformers on two sequences were $7.7\times10^{-6}$ for the 0.5B student and $2.9\times10^{-5}$ for its teacher. On the first two larger-study examples they were $5.36\times10^{-6}$ for the 1.5B student and $1.68\times10^{-4}$ for the 3B teacher. Both models matched all 24 top tokens. We checked incremental against dense decoding, compared moment gradients with dense FP64 gradients and enumerated feasible allocations for 125 small problems. Floating-point ties can differ between CPU rate curves and GPU runs.

\clearpage
\section{Separating reconstruction from allocation}\label{app:extra}

\label{sec:ablations}
Does fitting the tail help if we leave the number of entries at each position unchanged? We test this on the 0.5B student. \emph{Mass} allocates entries in descending order of teacher probability across all positions, subject to the same count cap. \emph{Mass + fit} keeps these counts and optimizes the support and tail. \emph{Allocated top} uses our allocation procedure with the baseline's top-probability support and conditional student tail.

\begin{table}[h]
\centering\small
\caption{\textbf{Ablations on Qwen2.5-0.5B.} We fix the budget at 12 bytes per position and pool three translation directions for seed 4101. Disagreement is measured against \full{}.}
\label{tab:ablation}
\begin{tabular*}{.46\textwidth}{@{\extracolsep{\fill}}lrrr@{}}
\toprule
Method & $10^3J$ & Dis. (\%) & PPL\\
\midrule
\topfour{} & 6.657 & 5.16 & 15.67\\
Mass & 2.526 & 2.11 & 15.67\\
Mass + fit & 0.750 & 1.49 & 15.64\\
Allocated top & 1.548 & 1.83 & 15.65\\
\ours{} & \textbf{0.598} & \textbf{1.33} & 15.64\\
\bottomrule
\end{tabular*}
\end{table}

Most of the improvement in Table~\ref{tab:ablation} comes from fitting the reconstruction. With the Mass counts fixed, $10^3J$ falls from 2.526 to 0.750. Optimizing the counts brings it to 0.598. The two fitted methods also become closer in distortion as the budget increases (Figure~\ref{fig:rate} in Appendix~\ref{app:codec}).

\subsection{Storage and fidelity across budgets}
Before the sweep we fixed the budget grid, the two target divergences and seeds 7201 and 7202. Each cell of Table~\ref{tab:budget} pools six fits on the original training and test examples. We pair each fit with a 36-update \full{} run.

At $R$ bytes per position, \topk{} stores $R/3$ entries. For both samplers we replace 96 by $8R$ in the 18-bit schedule of Appendix~\ref{app:qwen}. RSKD (IID) draws independently with replacement at temperature one \citep{ansh}. \draws{} uses systematic sampling. We average sampled embeddings and hold one file fixed across seeds for each direction, sampler and rate. Both fitted methods reserve one byte per position for counts and mixture weights and allow up to 15 entries. All five methods read serialized targets back before fitting.

\begin{table}[h]
\centering\small
\caption{\textbf{File sizes and contribution of allocation.} We sum file sizes over the three directions. Both fitted methods have the same size, as do both samplers. Disagreement is in percent. Ratio divides pooled $J$ for \ours{} by $J$ for Mass + fit. Wins count direction--seed pairs with lower $J$ for \ours{}.}
\label{tab:cost}
\begin{tabular*}{\linewidth}{@{\extracolsep{\fill}}lrrrrrrrr@{}}
\toprule
&\multicolumn{3}{c}{Total bytes}&\multicolumn{2}{c}{Disagreement}&\multicolumn{3}{c}{Replay comparison}\\
\cmidrule(lr){2-4}\cmidrule(lr){5-6}\cmidrule(l){7-9}
Cap & Fitted & \topk{} & Samplers & \ours{} & Mass + fit & Ratio & 95\% interval & Wins\\
\midrule
\readrows cost_rows.tex 
\bottomrule
\end{tabular*}
\end{table}

The intervals in Table~\ref{tab:cost} use 10,000 bootstrap samples of prompts within each direction. We keep both seeds and all methods together. These intervals describe variation across test prompts conditional on the fitted models and sampled files. They exclude variation across new tasks, training seeds and cache draws.

\begin{table}[h]
\centering\small
\caption{\textbf{Other metrics across budgets.} Disagreement uses the matched \full{} student. Perplexity uses the reference translation and excludes the stop token. Column headings give average bytes per training position.}
\label{tab:rates_aux}
\begin{tabular*}{.93\linewidth}{@{\extracolsep{\fill}}lrrrrrrrr@{}}
\toprule
&\multicolumn{4}{c}{Disagreement (\%)}&\multicolumn{4}{c}{Content perplexity}\\
\cmidrule(lr){2-5}\cmidrule(l){6-9}
Method & 6 & 9 & 12 & 18 & 6 & 9 & 12 & 18\\
\midrule
\readrows more_rows.tex 
\bottomrule
\end{tabular*}
\end{table}

\clearpage
\section{Predicting the effect of a cache before training}\label{app:forecast}
\subsection{A fixed sequence of updates}
The batch criterion treats positions as independent draws. If the order is known, can we predict replay error more accurately? To account for which positions occur together, we use the actual SGD batches $B_t$ and hold each Jacobian $G_{i,0}$ at its initial value. Summing Eq.~\eqref{eq:param} estimates the parameter displacement of cache $a$ relative to full distillation after $T$ steps of size $\eta$,
\begin{equation}
 d_a=-\eta\lambda\sum_{t=1}^T\frac{1}{|B_t|}
 \sum_{i\in B_t}G_{i,0}^{\top}r_{i,a}.
 \label{eq:displacement}
\end{equation}
Let $F_p$ and $F_e$ be the initial parameter Fisher matrices on training probes and evaluation prefixes. We predict $J_a$ by $q_a=d_a^\top F_p d_a/2$. With $H=\eta T$, the first term below measures probe mismatch and the second bounds the cost of linearization.
\begin{proposition}\label{prop:forecast}
Fix the batches and step size in Eq.~\eqref{eq:displacement}. Suppose all full and compressed batch gradients are bounded by $U$ and $L$-Lipschitz on a convex neighborhood of both SGD trajectories. Let $f(u,v)$ be the average evaluation divergence of Eq.~\eqref{eq:replay} between models displaced from initialization by $u$ and $v$. Suppose its third derivative on this product neighborhood has operator norm at most $K$. Then
\[
 \left|J_a-q_a\right|\ \leq\
 \tfrac12\norm{F_e-F_p}_{\rm op}\norm{d_a}^2
 +\left(2\norm{F_e}_{\rm op}LU^2+\tfrac{\sqrt{2}}{3}KU^3\right)H^3 .
\]
\end{proposition}
\begin{proof}
Each trajectory moves at most $t\eta U$ in $t$ updates. Replacing each gradient by its value at initialization therefore changes the final displacement by at most $LU\eta^2 T(T-1)/2$. Subtracting the two frozen sums cancels the label gradient and gives $d_a$ by Eq.~\eqref{eq:param}. Thus the actual difference $w=u-v$ satisfies $\norm{w-d_a}\le LUH^2$ and $\max(\norm{w},\norm{d_a})\le 2UH$. By Eq.~\eqref{eq:integral}, the quadratic Taylor polynomial of $f$ at $(0,0)$ is $w^\top F_e w/2$. Its remainder is bounded by $K(\sqrt{2}UH)^3/6$. Replacing $w$ by $d_a$ in the polynomial costs at most $\norm{F_e}_{\rm op}\norm{w-d_a}\norm{w+d_a}/2$. Changing the Fisher matrix gives the first term in the bound.
\end{proof}
A score gap exceeding the sum of both bounds certifies the ordering. We did not estimate these constants. The bound can be vacuous for long schedules and does not cover Adam.

\subsection{Forecast protocol and results}
For Pythia (Appendix~\ref{app:pythia}) we draw all 40 batches in advance at ranks one and eight (seeds 7401 and 7402). We backpropagate the accumulated errors at initialization. To compute $q_a$ without forming $F_p$, we average half the variance of the directional logit derivative along $d_a$ under the initial student on 128 training prefixes ($13+32j$, $0\le j<128$). We save all scores before fitting.

\begin{table}[h]
\centering\small
\caption{\textbf{Rankings at initialization.} Each rank has 48 pairwise comparisons across eight windows. The final two columns count how often the predicted winner minimizes $J$ and report mean $J$ for the selected cache. Comparisons share windows and models.}
\label{tab:forecast}
\begin{tabular*}{.88\textwidth}{@{\extracolsep{\fill}}lrrrrr@{}}
\toprule
Score & Rank 1 & Rank 8 & Total & Best of four & Selected $10^6J$\\
\midrule
$D$ & 25 & 25 & 50 & 0/16 & 422.53\\
$S_{64}$ & 33 & 33 & 66 & 14/16 & 8.08\\
$\norm{d_a}^2$ & 38 & 40 & 78 & 14/16 & 8.08\\
$q_a$ & 43 & 45 & 88 & 14/16 & 8.08\\
\bottomrule
\end{tabular*}
\end{table}

Both $S_{64}$ and $q_a$ always chose \shared{}, so always correcting also wins 14/16. The Fisher score orders more pairs (88 versus 66). Mean $10^6J$ was 422.53 for \ours{}, 8.08 for \shared{}, 19.01 for \signed{} and 41.34 for \topfour{}. With hindsight, choosing \signed{} twice lowers the mean to 8.07.

\paragraph{Varying the cost of correction.}
We scored five group counts (Appendix~\ref{app:pythia}) before training at rank four (seed 7411). Mean $10^6J$ fell from 23.69 without correction to 0.52, 0.66, 0.69, 1.77 and 8.32 with 1, 4, 8, 16 and 32 groups. Correction helped 39/40 times. $D$, $S_{64}$, $\norm{d_a}^2$ and $q_a$ correctly predicted the sign in 1, 25, 33 and 39 cases. Fisher missed the only harmful correction. One group always won. Batch and gradient scores picked it eight times, Fisher six, averaging $10^6J=0.55$.

\clearpage
\section{Allocating One Entry per Position on Average}\label{app:decision}
\paragraph{Design.}
To study allocation under a tight budget, we replaced the base student with Qwen2.5-0.5B-Instruct and kept the 1.5B teacher and OPUS splits fixed. We trained rank-four adapters in the final two blocks for 36 Adam steps with the previously selected learning rate of 0.001 and seeds 7501 and 7502.

All four original methods use exactly 24,036 bytes, enough for one entry per position on average. Fixed + fit stores one entry everywhere. For each direction Mass + fit and Gap + fit allocate counts by the largest teacher probabilities and absolute teacher--student differences. We added Gap + fit after inspecting the assigned counts and before training. Thus any two methods assigning the same count at a position transmit the same record there.

\paragraph{Where the entries go.}
Relative to Mass + fit, \ours{} moves 2,527 of 6,009 entries, measured as half the sum of absolute count differences. Table~\ref{tab:where} uses only the training prefixes before adaptation.

\begin{table}[h]
\centering\small
\caption{\textbf{Training positions grouped by changes in entry count.} The comparison is \ours{} relative to Mass + fit. Both probabilities refer to the teacher's top token. Agreement denotes the fraction of positions at which the teacher and initial student predict the same token.}
\label{tab:where}
\begin{tabular*}{.88\linewidth}{@{\extracolsep{\fill}}lrrrr@{}}
\toprule
Change & Positions & Teacher probability & Student probability & Agreement (\%)\\
\midrule
Fewer entries & 2,507 & 0.948 & 0.937 & 97.1\\
Same count & 2,137 & 0.855 & 0.499 & 65.2\\
More entries & 1,365 & 0.520 & 0.251 & 34.2\\
\bottomrule
\end{tabular*}
\end{table}

\paragraph{Evaluation.}
The primary measure is the fraction of decoded translations that differ from the paired \full{} model under the 20-token rule. We also compare strings up to the first sentence boundary, stop frequencies, replay error and corpus chrF. We resample 192 prompts within each direction 10,000 times, preserving the pairing across seeds and methods. Intervals are marginal and conditional on the fitted models. This follow-up uses previously studied texts.

\begin{table}[h]
\centering\small
\caption{\textbf{Instruction-tuned translation at four bytes per position.} Dis. measures disagreement with \full{} on the most likely token under the reference prefix. Changed and First measure disagreement on whole decoded strings and first sentences. Stop counts outputs containing a stop token. These four columns and the last three are percentages. The final columns break down Changed by direction, pooling both seeds.}
\label{tab:decision}
\begin{tabular*}{\textwidth}{@{\extracolsep{\fill}}lrrrrrrrrr@{}}
\toprule
Method & $10^3J$ & Dis. & Changed & First & Stop & chrF & DE--EN & FR--EN & EN--ES\\
\midrule
\readrows decision_rows.tex
\bottomrule
\end{tabular*}
\end{table}

\paragraph{Results.}
Against Gap + fit, \ours{} preserved more translations in five direction--seed pairs and tied in the sixth. Replay error fell in all six pairs, with a pooled reduction of 38.0\%. The ratio of replay errors was 0.620 with paired 95\% prompt interval $[0.613,0.628]$. The reduction in first-sentence disagreement was 2.26 percentage points $[1.04,3.56]$. Both methods stopped within 20 tokens on 99.05\% of prompts, making the comparison less sensitive to truncation than in the base model study. The corresponding difference in chrF for \ours{} minus Gap + fit was $-0.046$ points $[-0.170,0.077]$.

Relative to Fixed + fit and Mass + fit, \ours{} reduced the number of changed strings by 45\% and 53\%, respectively. The absolute reductions were 9.38 percentage points $[7.29,11.46]$ and 12.85 points $[10.85,14.93]$. All four cached students generated nonempty outputs on every prompt.

\paragraph{Additional controls.}
The question-answering results prompted three additional controls. Before changing either fitting or allocation, we checked that regenerating \ours{} reproduced the original file byte for byte. With probability-space fitting and squared probability allocation, $10^3J$ was 6.686, 236 strings changed and chrF was 35.55. With embedding fitting and the same allocation criterion, these values were 1.522, 145 and 35.73. For JS + fit they were 1.063, 124 and 35.73. Thus fitting the mean output vector instead of the token probabilities, with the same allocation criterion, reduces changed translations from 236 to 145 out of 1,152. The two successive reductions in changed strings were 7.90 and 1.82 percentage points (paired 95\% prompt intervals $[6.25,9.64]$ and $[0.69,3.04]$). For JS + fit minus \ours{} the interval was $[-1.82,0.43]$ points. These exploratory intervals condition on the fitted models and do not adjust for method selection.

\clearpage
\section{Numerical answer generation}\label{app:numbers}
\paragraph{Selection and formatting.}
Can we reproduce an all-block update even when the student rarely solves the task? We distill Qwen2.5-1.5B-Instruct into Qwen2.5-0.5B-Instruct on the main configuration of GSM8K \citep{gsm} at revision \texttt{740312add88f781978c0658806c59bc2815b9866}. We shuffled the training and test splits independently with seeds 7310 and 7311. We took the first 128 training and 192 test questions with distinct question strings, integer targets after comma removal, at most eight answer tokens including the stop marker, and at most 96 tokens overall. This last filter uses the reference answer length. We appended \emph{Return only the integer answer.} to the user question and opened the assistant turn. Only the final answer and the end-of-turn marker receive supervision, giving 424 training positions and 633 test positions. We omitted worked solutions.

\paragraph{Training and evaluation.}
To test whether fidelity persists when adaptation extends throughout the network, we place rank-four adapters on the attention output and MLP down projections in all 24 student blocks. The embedding table, output layer and all other weights remain fixed. With seeds 7301 and 7302 we paired the initialization and one shuffled pass over the training questions. We used 32 Adam updates with four questions per batch, step size $0.0003$ and gradient norm clipping at one. Except for Labels, each method uses equal teacher and label weights. We chose the schedule in advance and evaluated the final iterate.

We evaluate replay on reference prefixes through the stop position. For generation we remove the reference answer, decode greedily for up to eight tokens and truncate at the first end-of-turn or end-of-text marker. We strip surrounding whitespace and commas and require exact equality with the reference integer. We use the same normalization for agreement with \full{}. The two seeds evaluate the same questions. Neither the sample nor the answer format supports comparison to published full-test GSM8K scores.

\begin{table}[h]
\centering\small
\caption{\textbf{Integer answers with adapters in every block.} Bytes count serialized teacher supervision over 424 positions, with the cap in parentheses for \ours{}. Disagreement (Dis., \%) and content perplexity use reference prefixes. Matches count normalized greedy strings equal to \full{} across 384 question--seed pairs. Hits count exact answers out of 192 per seed.}
\label{tab:answer}
\begin{tabular*}{\linewidth}{@{\extracolsep{\fill}}lrrrrrrrr@{}}
\toprule
& & & & & & \multicolumn{2}{c}{Hits by seed} &\\
\cmidrule(lr){7-8}
Method & Bytes & $10^3J$ & Dis. & PPL & Matches & 7301 & 7302 & Accuracy (\%)\\
\midrule
\readrows answer_rows.tex 
\bottomrule
\end{tabular*}
\end{table}

\paragraph{Results.}
At twelve bytes, \ours{} reduces $J$ by a factor of 12.0 relative to \topfour{} and 1.65 relative to Mass + fit. The ordering holds for both seeds, although the absolute divergences vary. For seeds 7301 and 7302 the respective $10^3J$ values are 21.596 and 3.253 for \topfour{}, 2.923 and 0.490 for Mass + fit, and 1.736 and 0.336 for \ours{}. The six-byte cache has a slightly lower pooled divergence than \topfour{} but the ordering reverses on the second seed.

At twelve bytes, \ours{} matches the exact output of \full{} on 51 more cases than \topfour{} and seven more than Mass + fit. Resampling 192 questions with replacement 10,000 times and retaining both seeds gives paired 95\% intervals of $[9.64,17.19]$ and $[0.52,3.39]$ percentage points for the two improvements in agreement. All outputs were nonempty. The reference student answered only six of 384 question--seed pairs correctly, compared with 16 for Labels. These results show that a cache can preserve the behavior of a student adapted in every block, even when that student answers few questions correctly. They provide no evidence of improved mathematical reasoning.

\clearpage
\section{A Fisher bound for probability-based allocation}\label{app:jsbound}

Why might JS + fit rank two records differently from \ours{}? Write $\widehat t$ for the decoded distribution and $u=(t+\widehat t)/2$. Its allocation cost is $\mathrm{JS}(t,\widehat t)=[\mathrm{KL}(t\|u)+\mathrm{KL}(\widehat t\|u)]/2$. Let $C_u=\operatorname{diag}(u)-uu^\top$ be the categorical Fisher in logit coordinates at the mixture. For residual $r=E^\top(t-\widehat t)$ and any hidden-state change $v$,
\begin{equation}
 |v^\top r|^2 \le 8\,\mathrm{JS}(t,\widehat t)\, v^\top E^\top C_u E v .
 \label{eq:jsmetric}
\end{equation}
The quadratic form measures the variance of the logit changes $Ev$ under $u$. Hence JS controls the loss error for a given variance. Each candidate defines its own Fisher metric, which may differ from the student's.

For a change $v$ in a hidden state, the error in the change of the soft loss is exactly $v^\top E^\top(t-\widehat t)$. Equation~\eqref{eq:uniform} maximizes this quantity over a Euclidean ball. A different normalization asks how much the logits vary on the tokens to which the teacher or the reconstruction gives appreciable mass.

The last inequality below is the classical comparison of triangular discrimination with Jensen--Shannon divergence \citep[Proposition~3.1]{taneja}. In our notation the middle sum is twice the triangular discrimination. The first inequality projects this comparison into the student's output space, where it bounds how compression alters a loss difference along a hidden-state update. We give the short derivation to make the normalization explicit.

\begin{proposition}
Let $t$ and $\widehat t$ be probability distributions, $u=(t+\widehat t)/2$, $F_u=E^\top C_u E$ and $r=E^\top(t-\widehat t)$. Then $r$ is in the range of $F_u$ and, with natural logarithms,
\[
 \sup_{v^\top F_u v\le 1} |v^\top r|^2
 =r^\top F_u^\dagger r
 \ \le\ \sum_{j:u_j>0}\frac{(t_j-\widehat t_j)^2}{u_j}
 \ \le\ 8\,\mathrm{JS}(t,\widehat t).
\]
The constant eight cannot be reduced uniformly over output matrices and distributions.
\end{proposition}
\begin{proof}
Let $a_j=(t_j-\widehat t_j)/(2u_j)$ on the support of $u$. Then $|a_j|\le 1$ and $\E_u a=0$. Writing $z=Ev$, we have
\[
 |v^\top r|^2=4\left|\E_u[(z-\E_u z)a]\right|^2
 \le 4\operatorname{Var}_u(z)\E_u a^2.
\]
Since $\operatorname{Var}_u(z)=v^\top F_u v$, every null direction of $F_u$ is orthogonal to $r$. Restricting to its range and applying Cauchy--Schwarz there gives the displayed supremum, attained in the direction $F_u^\dagger r$ when $r\ne 0$.

Write $\mathrm{JS}(t,\widehat t)=\E_u f(a)$ where
$f(x)=((1+x)\log(1+x)+(1-x)\log(1-x))/2$
with continuous endpoint values. We have $f(0)=f'(0)=0$ and $f''(x)=1/(1-x^2)\ge1$ on $(-1,1)$. Thus $\E_u f(a)\ge\E_u a^2/2$. This proves Eq.~\eqref{eq:jsmetric}. For sharpness, take $u=(1/2,1/2)$, $a=(\epsilon,-\epsilon)$ and a single-column output matrix $(1,-1)^\top$. The supremum equals $4\epsilon^2$ and $f(\epsilon)=\epsilon^2/2+O(\epsilon^4)$.
\end{proof}

\paragraph{What the encoder controls.}
Summing over positions and applying Cauchy--Schwarz again yields
\[
 \left|\frac1n\sum_i v_i^\top r_i\right|
 \le
 \left(\frac8n\sum_i \mathrm{JS}(t_i,\widehat t_i)\right)^{1/2}
 \left(\frac1n\sum_i v_i^\top F_{u_i}v_i\right)^{1/2}.
\]
Among the available records, JS + fit minimizes the first factor up to the allocation gap. The choice of records also changes the second factor, however, so decreasing JS need not tighten the bound for a particular update. The argument requires normalized targets and thus excludes unconstrained vector corrections. Here the Fisher metric describes a change in hidden states. In Appendix~\ref{app:forecast}, the parameter Fisher measures how an update changes predictions and accounts for interactions across training positions.

We derived this interpretation after examining the allocation results. It explains what the criterion controls but gives no guarantee of optimality along a particular training trajectory.

\clearpage
\section{Comparing allocation criteria}\label{app:alternative}
\paragraph{Controlled change.}
Would a simpler rule spend the same bytes as effectively? For each position and count, we first choose the tokens and mixture weight that minimize gradient error among our candidates. All rules below then choose from this common set of records. The probability-only control in Appendix~\ref{app:qa} changes the reconstruction as well.

Top-1 and \topfour{} use the conditional student tail with no header and cost three and twelve bytes. Other caches have a four-byte cap. Entropy gives the $k$th entry at position $i$ marginal value $H(s_i)/k$ and assigns slots by descending value. This heuristic uses the initial student entropy.

We implement the remaining rules by changing only the cost supplied to the allocation algorithm. Write $\widehat t$ for a candidate distribution and $e=t-\widehat t$ for its error. We consider $\|e\|_2^2$, forward KL from $t$ to $\widehat t$, and Jensen--Shannon divergence. For numerical stability the two divergence calculations floor the arguments of logarithms at $10^{-30}$. The random control uses $\|R^\top e\|^2$ with independent entries $R_{ij}\sim\mathcal N(0,1/128)$ and 128 columns, fixed across positions. The random embedding is independent of $E$. In expectation its cost equals $\|e\|_2^2$. The local Fisher rule computes the variance of $E E^\top e$ under the initial student restricted to its top 32 tokens and renormalized. This is a low-cost approximation to the logit Fisher norm of a single hidden-state update. It ignores correlations across positions. The schedule-dependent rule of Appendix~\ref{app:conditional} operates on accumulated parameter errors instead.

\subsection{A second language model family}
We use GPT-2 \citep{gpttwobase} to supervise DistilGPT2 \citep{distilcheckpoint}. For each of \emph{Pride and Prejudice}, \emph{The Adventures of Sherlock Holmes} and \emph{Moby-Dick}, we start at character 400,000 and split the next 12,480 GPT-2 tokens into 192 blocks of 65 tokens. These passages are disjoint from the Pythia excerpts. We use 128 blocks for training and the next 64 for testing, with 64 next-token predictions per block. Position indices restart in each block. Each book has a separate cache and student.

We train both rank-four factors on the attention output and MLP down projections in all six blocks. With equal label and teacher weights except for Labels, we run two shuffled passes of 32 updates each at batch size four, with Adam, learning rate 0.0003, clipping at one and seeds 8301 and 8302. We freeze all other parameters, including the tied embedding matrix. We check that the adapted model at initialization agrees with the unmodified model. Each comparison uses the same initial factors and order. Perplexity and token accuracy use the observed next tokens. Agreement uses the corresponding \full{} run.

\begin{table}[h]
\centering\small
\caption{\textbf{DistilGPT2 on disjoint book excerpts.} Disagreement and accuracy are percentages. Lost is the percentage of all positions where \full{} predicts the observed token and the cache-trained model does not. Wins counts the book--seed pairs with lower $J$ for \ours{} than for the indicated row.}
\label{tab:independent}
\begin{tabular*}{.98\linewidth}{@{\extracolsep{\fill}}lrrrrrr@{}}
\toprule
Method & $10^3J$ & Dis. & PPL & Accuracy & Lost & Wins out of 6\\
\midrule
\readrows independent_rows.tex
\bottomrule
\end{tabular*}
\end{table}

Jensen--Shannon and forward KL beat embedding allocation in all six fits. Labels yields the lowest perplexity.

\paragraph{Shared correction.}
After these comparisons we reserved 432 of 32,768 bytes for a single four-bit vector, pruning as in Section~\ref{sec:shared}. Mean $10^3J$ fell to 2.654 for \ours{}, 2.789 for Gap + fit and 2.284 for JS + fit. Each improved in all six fits. Corrected JS + fit had the lowest $J$ of the three in every fit. Its token disagreement was 3.21\% and its perplexity was 63.42.

\clearpage
\section{Answer preservation under structured generation}\label{app:qa}
Equal accuracy can hide changes in which questions a student answers correctly. On SQuAD, Labels and \full{} each answer 451 of 640 question--seed pairs correctly, yet Labels loses 33 correct answers and gains 33 others. At four bytes per position, \ours{} loses one and gains three. Probability only also retains 450 correct answers.

\paragraph{Protocol.}
We shuffled SQuAD v1.1 \citep{sqbench} with seeds 8251 and 8252, sampling 192 training and 320 validation examples from distinct passages of at most 600 characters. We requested the shortest answer in a single-field JSON object. We limited the first formatted reference to 12 tokens including the stop token. The 128-token total cap left only 125 eligible validation passages, so before fitting we extended it to 192 for validation. There were 1,568 training and 2,646 validation prediction positions. The evidence archive contains the revision and row indices.

We used the same instruction-tuned teacher, student, all-block adapters and optimizer as Appendix~\ref{app:numbers}, with 48 updates in one pass and seeds 8201 and 8202. We evaluated the final iterate.

\paragraph{Scoring.}
We decode greedily until the first end-of-turn or end-of-text symbol, with a limit of 12 tokens. A valid object contains exactly one key named \texttt{answer} with a string value. A correct answer must also match any provided reference after lowercasing, deleting ASCII punctuation, removing English articles and collapsing whitespace. Exact output agreement with \full{} uses the decoded strings after stripping surrounding whitespace. For paired intervals we resample questions 10,000 times with both seeds and all methods attached.

Similar results for probability and embedding allocation motivated a further control. Our \emph{Probability only} control projects the teacher distribution onto the tail segment in probability space, rounds the coefficient to the same four-bit grid and selects supports and counts by squared probability error. Training still uses the resulting mean embedding.

\begin{table}[h]
\centering\small
\caption{\textbf{Question answering with a required output format.} Each row contains 640 question--seed pairs. Valid counts responses satisfying the schema. Lost and gained refer to correct answers relative to \full{}. Changed counts any change in the decoded response. The four-byte methods use 6,272 bytes each. Top-1 uses 4,704 and \topfour{} uses 18,816.}
\label{tab:sqans}
\begin{tabular*}{\linewidth}{@{\extracolsep{\fill}}lrrrrrrr@{}}
\toprule
Method & $10^3J$ & Valid & Correct & Lost & Gained & Changed & Accuracy (\%)\\
\midrule
\readrows verification_rows.tex
\bottomrule
\end{tabular*}
\end{table}

\paragraph{Computation and storage.}
We timed three passes from the training hidden states to the serialized records on a GTX 1650 Ti Max-Q with resident output matrices. Median times were 3.18 seconds for \ours{}, 3.27 for Gap + fit and 1.08 for \topfour{}. Decoding each took about 0.81 seconds given the initial student states. Extracting training states separately took 43.8 seconds for the teacher and 12.9 for the student. The initial student is needed for the fitted encoder and for the conditional tail of our Top-$k$ comparator. We reuse the decoded targets across runs. The four-byte stream reduces stored supervision threefold relative to \topfour{}, but materializing all decoded FP32 vectors still takes 5,619,712 bytes under either method. Mean training time was 25.94 seconds for \ours{} and 26.07 for \topfour{}. The saving is in storage.

\paragraph{Evaluation check.}
After the first two conditions we accelerated generation by verifying the reference completion in parallel, including its stop token. We accept it only if the causal model predicts each successive token greedily. Otherwise we decode again from the prompt alone. On the first \full{} run both procedures returned identical strings for all 320 questions.

\clearpage
\section{Can the encoder use the training schedule?}\label{app:conditional}
In Appendix~\ref{app:forecast}, the Fisher score correctly ordered 88 of 96 cache pairs, compared with 50 for $D$ and 66 for $S_{64}$. Yet the Fisher and batch scores chose \shared{} in all 16 cases, winning 14. Would the metric matter more if we used it to fit the correction directly?

\paragraph{A restricted least-squares problem.}
To isolate the correction, we hold the pruned records of \shared{} fixed and fit a single 2,048-dimensional vector. Write $r$ for its residuals before adding the correction. Let $U$ have five columns, the mean of $r$ over the window and its means over each successive ten-step quarter of the realized training batches. Write $d_0$ for Eq.~\eqref{eq:displacement} evaluated with $r$ and $L$ for the matrix whose $j$th column evaluates that expression with $r_i$ replaced by column $j$ of $U$ for every position. Adding $U\beta$ changes the displacement to $d_0-L\beta$. We choose coefficients by ridge regression,
\[
 \beta=(L^\top M L+\rho I)^{-1}L^\top M d_0,\qquad
 \rho=10^{-5}\operatorname{tr}(L^\top M L)/5.
\]
This minimizes the squared $M$-norm of the estimated displacement plus $\rho\|\beta\|^2$. We use either $M=I$ or half the probe Fisher of Appendix~\ref{app:forecast}. For the latter, we compute the Gram matrix by taking inner products of centered directional logit derivatives weighted by their initial probabilities. We quantize the resulting vector once, using exactly the 1,152 bytes of \shared{}. The coefficients and basis are never sent. The choice depends on initialization and batch order even though the receiver can decode the message without either.

\paragraph{Experimental design.}
We used rank four and two new seeds, 8101 and 8102. We froze all sixteen sets of corrections and their scores before fitting any of the corresponding students. Each window uses the same data and 40-step SGD protocol as Appendix~\ref{app:pythia}. For a direct test of reuse we exchanged the two fitted vectors between seeds, retaining the same examples, underlying records and optimizer settings. Both initialization and the sampled positions change in this comparison.

\begin{table}[h]
\centering\small
\caption{\textbf{Schedule dependence on Pythia.} Mean $10^6J$ over eight windows per seed. Wins count the 16 window--seed pairs with lower divergence than the standard mean correction. The last column measures token disagreement with \full{}.}
\label{tab:conditional}
\begin{tabular*}{.91\textwidth}{@{\extracolsep{\fill}}lrrrrr@{}}
\toprule
Correction & Seed 8101 & Seed 8102 & Pooled & Wins & Dis. (\%)\\
\midrule
\ours{} without correction & 21.801 & 21.529 & 21.665 & 0 & 0.220\\
Window mean (\shared{}) & 0.573 & 1.022 & 0.797 & --- & 0.034\\
Mean over scheduled draws & 0.454 & 0.805 & 0.630 & 13 & 0.040\\
Identity fit & 0.439 & 0.678 & 0.558 & 12 & 0.043\\
Fisher fit & 0.479 & 0.694 & 0.587 & 12 & 0.040\\
Identity fit, other seed & 0.666 & 1.075 & 0.870 & 5 & 0.040\\
Fisher fit, other seed & 0.832 & 1.044 & 0.938 & 4 & 0.040\\
\bottomrule
\end{tabular*}
\end{table}

\paragraph{Interpretation.}
On the schedule used for fitting, mean divergence falls by 30\% with the identity metric and 26\% with the Fisher metric. The Fisher fit beats the identity fit in eight of sixteen comparisons. Each fit also wins half its comparisons with the simple mean over scheduled draws. Neither improves average top-token agreement over \shared{}. When we exchange seeds, both fits lose their pooled advantage in divergence. For reuse across runs, these results favor taking the mean over all positions.

\clearpage
\section{A correction that can be reused across schedules}\label{app:kernel}
A correction tailored to one schedule lost its advantage when we changed seeds. We therefore ask whether averaging over both the schedule and the initial input factor can yield a reusable correction.
Neural tangent kernels describe how shared parameters couple learning across inputs. For example, \citet{krishnagopal2023graph} study how this coupling behaves as graphs grow. Here we hold the training set fixed and ask how the adapter's input Gram matrix weights pairs of compression errors at initialization.

\begin{proposition}
Let $X$ collect the adapter inputs in rows $x_i^\top$ and let $A$ be a random input factor satisfying $\E[A^\top A]=cI$. Suppose an adapter adds $BAx_i$ to each hidden state and $B$ starts at zero. Let $R$ have rows $r_i^\top$ and let $Z$ be a fixed matrix of features indexed by position. Use a correction $ZC$ and write $U=R-ZC$. For $m$ independent uniform draws $I_j$, independent of $A$, the mean squared gradient error in $B$ for the soft loss is
\[
 \E\left\|\frac1m\sum_j u_{I_j}(Ax_{I_j})^\top\right\|_F^2
 =\frac{c}{n^2}\operatorname{tr}(U^\top WU),\qquad
 W=(1-1/m)K+(n/m)\operatorname{diag}(K),\qquad K=XX^\top ,
\]
where $\operatorname{diag}(K)$ keeps only the diagonal of $K$.
\end{proposition}
\begin{proof}
Expanding the squared Frobenius norm gives one term for each pair of sampled positions. Expectation over $A$ gives $c(u_i^\top u_l)K_{il}$ for a pair $i,l$. For the $m$ self-pairs average the diagonal over $n$ positions. For the remaining $m(m-1)$ terms average over all $n^2$ ordered pairs, including coincident draws. Dividing by $m^2$ yields the formula.
\end{proof}
The diagonal term reflects repeated sampling of a single position, while the Gram matrix accounts for interactions between positions. Thus for $Z^\top W Z$ invertible, the optimal unquantized coefficient matrix is $(Z^\top WZ)^{-1}Z^\top WR$. A common invertible linear transformation of all output residuals cancels in the normal equations. When $Z$ has one constant column and $K$ has equal row sums and equal diagonal entries, this reduces to subtracting the ordinary mean.

\paragraph{Application to Pythia.}
We concatenate the two branch inputs from Appendix~\ref{app:pythia}, each divided by the square root of its width after normalization. Each row is then scaled by the inverse standard deviation in the final layer normalization. This scalar approximation omits the position-dependent projections in that normalization. The result concerns the initial gradient averaged over $m=2{,}560$ draws. It does not account for the trajectory or the quantization of the correction.

We use $Z=\mathbf1$ or append three leading eigenvectors of the centered Gram matrix (12 steps of width-12 orthogonal iteration, then subspace diagonalization). Each has norm $\sqrt n$ and positive largest absolute coordinate. Both parties must reproduce this basis. We prune as for the corresponding group counts and use 1,152 bytes per vector. Ranks two and eight use the same files with seeds 8111 and 8112.

The one-vector rule needs only row sums. With $Z=\mathbf1$, weight $r_i$ by
\[
 a_i=(1-1/m)\,x_i^\top\sum_l x_l + (n/m)\|x_i\|^2,\qquad
 C=\sum_i a_i r_i\big/\sum_i a_i .
\]
The weights may be negative. We compute the feature sum in a first pass and use it to accumulate the weighted residuals in a second pass. This avoids constructing $K$. Relative errors between the decoded vectors from the dense and linear-memory calculations were below $1.5\times10^{-6}$ in all eight windows.

\begin{table}[!h]
\centering\small
\caption{\textbf{Reusing the same correction across adapter ranks.} Mean $10^6J$ over eight text windows. Wins count window--rank pairs where the method improves on the window mean.}
\label{tab:kernel}
\begin{tabular*}{.89\linewidth}{@{\extracolsep{\fill}}lrrrrr@{}}
\toprule
Method & Vectors & Rank 2 & Rank 8 & Pooled & Wins out of 16\\
\midrule
\readrows basis_rows.tex
\bottomrule
\end{tabular*}
\end{table}

Since the weighted mean won 12 of 16 comparisons, we repeated the test at ranks $r=1,2,4,8$ with seeds $8410+r$. This time it won only 17 of 32, and mean $10^6J$ rose from 4.079 to 4.184. The initial advantage thus failed to replicate.

\clearpage
\section{Derivations and Comparison Protocols}\label{app:details}
\subsection{Why the loss bound is sharp}\label{app:sharp}
Let $\widehat{\mathcal L}$ denote the soft loss obtained by replacing $m_i$ by $\widehat m_i$ in Eq.~\eqref{eq:loss}, and set $\Delta=\widehat{\mathcal L}-\mathcal L_T$. The key to Theorem~\ref{thm:loss} is that the nonlinear term in the loss cancels. The remaining error is linear in the hidden states, so we can find its largest change over a ball exactly.
For any reference $H_0$ and $R\geq 0$,
\begin{equation}
 \sup_{\norm{H-H_0}_F\leq R\sqrt n}
 \left|\Delta(H)-\Delta(H_0)\right|=R\sqrt D .
 \label{eq:uniform}
\end{equation}
\begin{proof}
The log normalizers cancel, leaving
$\Delta(H)-\Delta(H_0)=n^{-1}\sum_i (h_i-h_{0,i})^\top r_i$.
Cauchy--Schwarz bounds the absolute difference by $\norm{H-H_0}_F\sqrt{D/n}$. This gives Eq.~\eqref{eq:uniform}, with equality for
$h_i-h_{0,i}=Rr_i/\sqrt D$ when $D>0$. If $D=0$, the discrepancy vanishes. Setting $H_0=H_A$ and $H=H_B$ gives $\widehat G-G=\lambda[\Delta(H_B)-\Delta(H_A)]$, since the label losses cancel. Taking $R=s(A,B)$ proves the pairwise bound. For the second claim, compare $\widehat H$ to any $H\in\mathcal H$ under the compressed objective. Their loss difference increases by at most $\lambda R\sqrt D$ under the full objective. Taking the infimum proves the claim.
\end{proof}

\subsection{Fitting the mixture in four bits}\label{app:projection}
The endpoints of the segment in Eq.~\eqref{eq:tail} give a uniform tail ($\alpha=0$) and the student's conditional tail ($\alpha=1$). We seek the point closest to the teacher's mean $m$. Writing $y=m-b-\rho a$ and $z=\rho(v_s-a)$, this amounts to minimizing $\norm{y-\alpha z}^2$. With four bits for $\alpha$, we project onto the segment and round to the nearest grid point,
\begin{equation}
 \widehat\alpha=\operatorname{round}_{1/15}
 \left(\left[\frac{y^\top z}{\norm z^2}\right]_{[0,1]}\right)
 \label{eq:project}
\end{equation}
for $z\ne0$. If $z=0$, both endpoints agree and we set $\widehat\alpha=0$. Rounding costs at most $\norm z^2/900$ in squared error since the interior optimum moves by at most $1/30$ and both endpoints are exactly representable.

\subsection{Translation comparisons}\label{app:pairing}
For the smaller study we train a separate 0.5B student per direction using a 1.5B teacher, rank-four adapters and 36 Adam updates \citep{adam}. Each direction has 192 training, 64 validation and 192 test sentences. On a disjoint split, we then distill a 3B teacher into one multilingual 1.5B student. We use 1,152 training, 288 validation and 960 test sentences, fitting rank-eight adapters for 288 updates over two epochs (Appendix~\ref{app:qwen}).

For the 0.5B student we also store systematic samples (\draws{}) or the four largest absolute teacher--student differences with signs (\signed{}). \draws{} uses a shared random offset within each position, unlike independent sampling \citep{ansh}. The 12-byte limit includes metadata. For \signed{} we apply the decoded differences directly to the mean (Appendix~\ref{app:qwen}). Two controls use labels alone (Labels) or mix them with initial student predictions (Self) \citep{born,menon}.

\paragraph{Uncertainty in translation quality.}
For the 1.5B student, we report paired 95\% prompt intervals using Appendix~\ref{app:generation}. \ours{} gains 4.17 chrF points over Labels ($[3.52,4.83]$) and 5.83 over Self ($[5.07,6.61]$). Its gain over \topfour{} is smaller and sensitive to the stopping rule. The difference falls from 0.31 points ($[0.03,0.57]$) at the token limit to 0.23 ($[-0.06,0.53]$) at the first sentence boundary.

\paragraph{Reusing the same files across adapter fits.}
For the 0.5B reuse experiment, the three \ours{} files together used 36,048 bytes, compared with 72,108 for each baseline. Pooled $10^3J$ was 2.474 for \ours{}, 5.592 for \topfour{} and 3.733 for \draws{}, reductions of 56\% and 34\%, respectively. The ratio to \topfour{} was 0.442 (paired 95\% prompt interval $[0.434,0.452]$). At six bytes per position, \ours{} improved on \draws{} in 24 of 36 fits. At twelve, it improved on both baselines in every fit.

\paragraph{Additional allocation comparisons.}
In the budget sweep, only \ours{} and Mass + fit reached the stricter threshold $10^3J\le1$, at nine and twelve bytes respectively. At six bytes, next-token disagreement fell from 3.99\% with Mass + fit to 3.00\% with \ours{} (Table~\ref{tab:budget} reports divergence).

\clearpage
\section{How restrictive are the assumptions?}\label{app:diameter}

\paragraph{What the diameter measures.}
Theorem~\ref{thm:loss} needs a common distance bound only when we compare a whole class of checkpoints. How large must that bound be? For a fixed set of training prefixes, let $h_i$ and $h_i'$ denote the two final hidden states at position $i$. The smallest valid class-wide constant is
\[
 R_{\mathcal H}=\sup_{H,H'\in\mathcal H}
 \left(\frac1n\sum_{i=1}^n\norm{h_i-h_i'}^2\right)^{1/2}.
\]
Bounded diameter is a familiar assumption in optimization \citep{zinkevichdomain}. Here it applies to representations rather than model weights. The factor $\sqrt n$ in Eq.~\eqref{eq:uniform} simply converts this root mean square into a Frobenius norm. Repeating the same data leaves $R_{\mathcal H}$ unchanged. A finite set of checkpoints with finite states always admits such a bound. For an entire network family, freezing the output matrix alone does not suffice.

\paragraph{What normalization guarantees.}
For an input $u\in\R^d$, RMSNorm \citep{rmsnorm} with stabilizer $\delta>0$ and fixed coordinate gains $\gamma$ gives
\[
 h(u)=\frac{\gamma\odot u}{\sqrt{\norm u^2/d+\delta}},
 \qquad
 \norm{h(u)}^2\le
 \norm{\gamma}_\infty^2\frac{\norm u^2}{\norm u^2/d+\delta}
 \le d\norm{\gamma}_\infty^2.
\]
The triangle inequality therefore bounds each pairwise distance by $2\sqrt d\,\norm{\gamma}_\infty$. The same argument applies to LayerNorm \citep{layernorm} after centering $u$, since a common fixed shift cancels in the difference. This reasoning requires that the state entering the output matrix is the normalized state. If gains or shifts vary without bound, or if an unconstrained residual is added after normalization, a separate bound is needed.

\paragraph{How large is the bound in practice?}
We performed a post hoc check on the nine Qwen2.5-1.5B checkpoints at step 288 (\full{}, \ours{} and \topfour{} for seeds 6201--6203). For $d=1{,}536$ and $\norm{\gamma}_\infty=8.875$, the architecture gives $R_{\mathcal H}\le 695.66$. Across all 36 unordered pairs, the measured distance $s$ ranged from 1.84 to 43.66, with median 40.82. The maximum bounds this finite set only.

We recomputed final hidden states on all 12,167 supervised training positions, including end tokens, using the stored inputs to the last two blocks and the saved adapters. We evaluated each checkpoint under all three sets of targets using Eq.~\eqref{eq:mix} with $\lambda=1/2$. This compares the same two checkpoints under different losses, regardless of which target trained them. We used FP32 CPU forward passes and FP64 accumulation for distances and mean losses.

\begin{center}
\begin{tabular}{lrrrrr}
\toprule
Cache & $\sqrt D$ & Median bound & Max.\ $|G-\widehat G|$ & Certified & Same winner\\
\midrule
\ours{} & 0.00583 & 0.119 & 0.000513 & 0/36 & 36/36\\
\topfour{} & 0.02153 & 0.440 & 0.001664 & 0/36 & 34/36\\
\bottomrule
\end{tabular}
\end{center}
For each pair we used its own distance in $\lambda s\sqrt D$. A pair is certified if $|\widehat G|$ exceeds this bound. The final column counts equal signs of the two gaps. The certificate is conservative even with measured distances because it allows all hidden-state changes to align with the errors. The comparisons share checkpoints and training data. They do not estimate a population success rate.

\paragraph{Other assumptions.}
The class-wide result bounds the excess full training loss in terms of the optimization gap $\epsilon$ on the compressed objective. Across a finite set, choosing the lowest compressed training loss gives $\epsilon=0$ within that set. This says nothing about global optimality over all adapter weights. Likewise, the minibatch identity in Section~\ref{sec:shared} assumes independent, uniform position draws, as in our Pythia runs. Shuffling whole sentences in Qwen does not satisfy this sampling model. The smoothness bounds in Appendices~\ref{app:geometry} and~\ref{app:forecast} apply to the specified gradient updates. We do not use them to certify clipped Adam trajectories.

\clearpage
\section{Working through the ADAPTIVE encoder}\label{app:worked}
\subsection{Reproducing Table~\ref{tab:example}}
Table~\ref{tab:example} shows why C and D are plausible choices. To verify that they also give the smaller gradient error, we need the five output vectors. To specify a student consistent with the probabilities $s$ in the table, take output vectors $e_v=(\log s_v,z_v)^\top$, where $z=(0,0,1,-1,0)$, and initial hidden state $(1,0)^\top$. The first coordinate gives the stated probabilities under softmax. The second makes the gradient sensitive to how probability is split between C and D.

We use the six-bit probability code from Appendix~\ref{app:codec}. The codes for A and B are 45 and 32, and those for C and D are 24 and 18. Decoding squares each code divided by 63. For example, the C and D record leaves $1-(24^2+18^2)/63^2\approx0.7732$ for A, B and E. Their initial probabilities sum to 0.75. At $\alpha=1$, A therefore receives $0.7732\times0.49/0.75\approx0.5052$.

\subsection{Fitting and comparing the two records}
The stored tokens contribute $b=\sum_{v\in S}\widehat t_v e_v$ to the mean. To distribute the remaining mass $\rho=1-\sum_{v\in S}\widehat t_v$, we mix two distributions over the omitted tokens. One is uniform and the other is the initial student's conditional distribution. Denoting their means by $a$ and $v_s$ gives
\begin{equation}
 \widehat m(\alpha)=b+\rho a+\alpha\rho(v_s-a).
 \label{eq:tail}
\end{equation}
Thus $\alpha=0$ spreads the missing probability uniformly and $\alpha=1$ follows the student. We choose the mixture whose mean is closest to $m$. This amounts to projecting $m$ onto a line segment and rounding to one of 16 values, so the mixture weight takes only four bits (Appendix~\ref{app:projection}).

For A and B the minimizing weight is 0, giving equal probabilities to C, D and E. For C and D the minimizing weight is 1. The squared errors $\|E^\top(t-\widehat t)\|^2$ are 0.005317 and 0.000133, respectively. In particular, storing A and B leaves the second coordinate of the reconstructed mean at zero instead of $0.15-0.08=0.07$. Storing C and D brings it to $(24^2-18^2)/63^2\approx0.0635$. The choice depends on the output vectors. The probabilities and disagreements alone do not determine the winner.

\subsection{Allocating the budget across positions}
We rank groups of entries by the reduction in error per entry. Moving from $k$ to $k'$ entries at a position saves $[d_i(k)-d_i(k')]/(k'-k)$ units of error per added entry. Following \citet{shoham}, we use the decreasing part of the lower convex envelope of each error curve to identify these groups. We take them in order of decreasing savings until the next group no longer fits. We spend any remaining bytes on smaller improvements.

The cutoff gives a lower bound on the best possible cost (Appendix~\ref{app:allocation}). On each of the three original 0.5B translation corpora, the relative gap is below $10^{-5}$. The allocation is therefore nearly optimal among our candidate records. The bound says nothing about records outside that set.

\begin{algorithm}[h]
\caption{\ours{} for offline distillation}
\label{alg:encoder}
\begin{algorithmic}[1]
\REQUIRE Teacher distributions $t_i$, initial predictions $s_i$, frozen readout $E$, budget $B\geq n$.
\FOR{each position $i$}
\STATE Compute $E^\top t_i$ and $E^\top s_i$.
\FOR{$k=0,\ldots,15$ (with $k<V$)}
\STATE Form the top $k$ sets by $t_{iv}$ and by $|t_{iv}-s_{iv}|$. Round the teacher probabilities in each.
\STATE Fit the mixture weight for each set by Eq.~\eqref{eq:project} and reconstruct the mean by Eq.~\eqref{eq:tail}.
\STATE Keep the better fit and record its cost $d_i(k)$.
\ENDFOR
\ENDFOR
\STATE Allocate up to $\lfloor(B-n)/3\rfloor$ entries by Section~\ref{sec:allocate}.
\STATE Write the selected records in prefix order.
\end{algorithmic}
\end{algorithm}

\clearpage
\section{Additional comparisons at matched storage}\label{app:sparse}
\paragraph{Sparse offline baselines.}
We added two baselines to test whether the gain survives a different treatment of the omitted tokens or random sampling from the teacher. For the 1.5B student we reuse the same training and test prefixes, initializations, batch orders and 288-step endpoint as in Table~\ref{tab:main}. To adapt the sparse target of \citet{rys} to our budget, we read the four IDs and six-bit probabilities from the original \topfour{} file, divide the four reconstructed probabilities by their sum and set all other probabilities to zero. We retain the full student softmax. This tests the target construction at four entries, without reproducing their kernel or larger storage budget.

For Random Sampling KD \citep{ansh}, we draw independently with replacement at temperature one (generator seed 7213). We store 64,890 IDs using the 18-bit schedule in Appendix~\ref{app:qwen}. We encode the IDs in order and average their output vectors separately at each position. The sampled file and \ours{} each occupy 146,003 bytes, versus 146,004 for both four-entry baselines. For these two added baselines we measure predictions on reference prefixes only. The three training seeds share one sampled file, so the results do not measure variation across draws.

\begin{table}[h]
\centering\small
\caption{\textbf{Offline baselines at 12 bytes per position.} We report $10^3J$ at each seed and the ratio of pooled replay error to that of \ours{}. We bootstrap prompts within each direction as in Appendix~\ref{app:generation}. The last column counts disagreements with \full{} on the next token out of 30,861 predictions.}
\begin{tabular*}{\linewidth}{@{\extracolsep{\fill}}lrrrrrr@{}}
\toprule
Method & 6201 & 6202 & 6203 & Ratio & 95\% interval & Disagreements\\
\midrule
Random Sampling KD & 30.974 & 22.580 & 37.286 & 28.48 & $[27.89,29.08]$ & 3,038\\
\topfour{} & 4.180 & 3.917 & 19.422 & 8.63 & $[8.46,8.81]$ & 1,665\\
\renormfour{} & 3.280 & 2.967 & 7.785 & 4.40 & $[4.31,4.49]$ & 1,219\\
\ours{} & 0.236 & 0.455 & 2.499 & 1.00 & --- & 505\\
\bottomrule
\end{tabular*}
\end{table}

\clearpage
\section{Does the allocation criterion transfer?}
\label{app:jscheck}
\paragraph{Changing one decision.}
For a fixed count, we keep the token IDs, quantized probabilities and mixture weight selected by \ours{}. To decide how many tokens to keep, we replace $d_i(k)$ in Eq.~\eqref{eq:allocate} with the Jensen--Shannon divergence between the teacher distribution and its reconstruction. We call this variant JS + fit. Appendix~\ref{app:jsbound} relates its cost to the Fisher geometry of the two distributions. The allocation criterion changes only the encoder. The decoder and file format are identical.

In the initial exploratory comparison, JS + fit reduced replay error in all 14 paired fits. The pooled reductions were 21\% on translation, 47\% on question answering and 27\% on book modeling (Appendices~\ref{app:decision}--\ref{app:qa}). We then tested the same choice in the two base-model experiments. We regenerated the original \ours{} files byte for byte before changing the allocation criterion. We also applied the shared correction to JS + fit, paying for it from the same budget.

\begin{table}[h]
\centering\small
\caption{\textbf{JS + fit lowers pooled replay error at all four budgets.} Entries are $10^3J$ for the 0.5B sweep in Table~\ref{tab:budget}. Wins count direction--seed pairs in which JS + fit has lower $J$ than \ours{}. Each column uses the same six fits per method across three directions and two seeds.}
\begin{tabular*}{\columnwidth}{@{\extracolsep{\fill}}lrrrr@{}}
\toprule
Bytes per position & 6 & 9 & 12 & 18\\
\midrule
\ours{} & 2.533 & 0.825 & 0.455 & 0.293\\
JS + fit & 2.223 & 0.742 & 0.427 & 0.279\\
JS + fit with correction & 2.651 & 1.003 & 0.619 & 0.350\\
Wins & 6/6 & 5/6 & 4/6 & 5/6\\
\bottomrule
\end{tabular*}
\end{table}

\paragraph{What changes at small budgets?}
The relative reduction in pooled $J$ falls from 12.2\% at six bytes to 4.7\% at eighteen. However, lower divergence does not always preserve more top choices. At twelve bytes the fraction of next tokens that differ from \full{} rises from 1.12\% to 1.22\%.

\paragraph{How much does the seed matter?}
For the 1.5B student we fix the checkpoint at 288 steps. On the original seeds, JS + fit reduces pooled $10^3J$ from 1.063 to 0.396. The third seed accounts for 98\% of the absolute reduction. On the first two seeds together, the reduction is 6.8\%. 

After seeing this variation, we trained \full{}, \ours{} and JS + fit on two further seeds without changing the data, files or hyperparameters. The reduction on these two seeds pooled is 9.1\%. All five seeds favor JS + fit on $J$, with a median relative reduction of 8.7\%. Five runs on shared data leave considerable uncertainty about the effect on new tasks.

\paragraph{Agreement and translation quality.}
Across the same 2,880 generations as in Section~\ref{sec:generation}, JS + fit increases agreement with \full{} by 5.69 percentage points (paired 95\% prompt interval $[4.51,6.84]$). Of the 164 extra matches, 157 come from the third seed. Corpus chrF against the human reference falls by 0.16 points (interval $[-0.32,-0.02]$). These exploratory intervals condition on the fitted models and do not account for selecting the variant.

\begin{table}[h]
\centering\small
\caption{\textbf{Effect of changing only the allocation rule and then adding a correction.} We report $10^3J$ by training seed on the 1.5B student. The last three columns summarize the original three seeds and use the same 20-token limit as Table~\ref{tab:quality}.}
\label{tab:jsseeds}
\begin{tabular*}{\linewidth}{@{\extracolsep{\fill}}lrrrrrrrr@{}}
\toprule
&\multicolumn{3}{c}{Original seeds}&\multicolumn{2}{c}{Additional seeds}&\multicolumn{3}{c}{Original runs}\\
\cmidrule(lr){2-4}\cmidrule(lr){5-6}\cmidrule(l){7-9}
Method & 6201 & 6202 & 6203 & 6204 & 6205 & Changed & Match (\%) & chrF\\
\midrule
\topfour{} & 4.180 & 3.917 & 19.422 & --- & --- & 1,562 & 45.8 & 29.56\\
\ours{} & 0.236 & 0.455 & 2.499 & 0.307 & 0.818 & 653 & 77.3 & 29.87\\
JS + fit & 0.228 & 0.416 & 0.544 & 0.296 & 0.726 & 489 & 83.0 & 29.71\\
JS + fit with correction & 0.249 & 0.535 & 2.837 & --- & --- & 670 & 76.7 & 29.75\\
\bottomrule
\end{tabular*}
\end{table}

\paragraph{When does the correction fail?}
On the original three 1.5B seeds, the correction costs 864 bytes out of 146,003. We measured the squared norm of the mean residual over the supervised positions in each actual training batch, then averaged across batches and seeds. The correction lowers this quantity by 19\% but increases replay error on every seed. This illustrates the scope of Eq.~\eqref{eq:batch}. Even when the residuals cancel more closely, the network can propagate them differently at different positions.

\end{document}